\documentclass[Afour,sagev,times]{sagej}
\usepackage{moreverb,url}

\PassOptionsToPackage{hyphens}{url}\usepackage[colorlinks,bookmarksopen,bookmarksnumbered,citecolor=red,urlcolor=red]{hyperref}

\newcommand\BibTeX{{\rmfamily B\kern-.05em \textsc{i\kern-.025em b}\kern-.08em
T\kern-.1667em\lower.7ex\hbox{E}\kern-.125emX}}

\usepackage{graphicx}
\usepackage{xcolor}
\usepackage{soul}
\usepackage{subcaption}
\usepackage{array}

\usepackage{algorithm}
\usepackage[noend]{algpseudocode}
\usepackage{booktabs}

\usepackage{todonotes}

\usepackage{amssymb}
\newtheorem{instance}{Visit}
\newcommand{\bexa}{\begin{instance}\rm}
\newcommand{\eexa}{\end{instance}}

\newtheorem{einstance}{Example}
\newcommand{\bexample}{\begin{einstance}\rm}
\newcommand{\eexample}{\end{einstance}}

\newtheorem{CQ}{CQ}
\newcommand{\bcq}{\begin{CQ}\rm}
\newcommand{\ecq}{\end{CQ}}
\newcommand{\prop}[1]{{\textit{#1}}}
\newcommand{\sug}{\textsc{EvalAf}}
\newcommand{\extarg}{\textsc{ExtendArg}}
\newcommand{\expaf}{\textsc{ExpAf}}

\newcommand{\argaspic}{\textsc{ArgAspic}}

\newtheorem{definition}{Definition}
\newtheorem{myprop}{Proposition}

\newtheorem{mycorollary}{Corollary}
\newtheorem{mylemma}{Lemma}

\newcommand{\lang}{\ensuremath{\mathcal{L}}}
\newcommand{\To}{\ensuremath{\Rightarrow}}

\newcommand{\Rules}{\ensuremath{\mathcal{R}}}
\newcommand{\mc}[1]{\ensuremath{\mathcal{#1}}}
\newcommand{\conc}{\ensuremath{\mathtt{Conc}}}
\newcommand{\sub}{\ensuremath{\mathtt{Sub}}}
\newcommand{\prem}{\ensuremath{\mathtt{Prem}}}
\newcommand{\toprulee}{\ensuremath{\mathtt{TopRule}}}

\newcommand{\aspic}{ASPIC$^{+}$}

\begin{document}
%\begin{frontmatter} % The preamble begins here.
\runninghead{K\"okciyan et al.}
%
%\pretitle{Pretitle}
\title{A Scheme-based Formalism for Explainable Argumentation in Decision Support Systems}

\author{Nadin K\"okciyan\affilnum{1} and Federico Castagna\affilnum{2} and Isabel Sassoon\affilnum{2} and Elizabeth Sklar\affilnum{3} and Simon Parsons\affilnum{3}}

\affiliation{\affilnum{1}University of Edinburgh, UK\\
\affilnum{2}Brunel University of London, UK\\
\affilnum{3}University of Lincoln, UK\\
}

%\corrauth{Nadin K\"okciyan, School of Informatics,
%University of Edinburgh,
%EH8~9AB, Edinburgh, UK.}

%\email{nadin.kokciyan@ed.ac.uk}

% Two or more authors:
%\begin{aug}
% \author[A]{\inits{N.K.}\fnms{Nadin} \snm{K\"okciyan}\ead[label=e1]{nadin.kokciyan@ed.ac.uk}%
% \thanks{Corresponding author. \printead{e1}.}}
% \author[B]{\inits{F.C.}\fnms{Federico} \snm{Castagna}\ead[label=e2]{federico.castagna@brunel.ac.uk}}
% \author[B]{\inits{I.S.}\fnms{Isabel} \snm{Sassoon}\ead[label=e3]{isabel.sassoon@brunel.ac.uk}}
% \author[C]{\inits{E.S.}\fnms{Elizabeth} \snm{Sklar}\ead[label=e4]{esklar@lincoln.ac.uk}}
% \author[E]{\inits{S.M.}\fnms{Sanjay} \snm{Modgil}\ead[label=e6]{sanjay.modgil@kcl.ac.uk}}
% \author[D]{\inits{S.P.}\fnms{Simon} \snm{Parsons}\ead[label=e5]{SParsons@lincoln.ac.uk}}
% \address[A]{School of Informatics, \orgname{University of Edinburgh},
% \cny{United Kingdom}\printead[presep={\\}]{e1}}
% \address[B]{Department of Computer Science, \orgname{Brunel University London},
% \cny{United Kingdom}\printead[presep={\\}]{e2,e3}}
% \address[C]{Lincoln Institute for Agri-Food Technology, \orgname{University of Lincoln}, \cny{United Kingdom}\printead[presep={\\}]{e4}}
% \address[E]{Department of Informatics, \orgname{King's College London}, \cny{United Kingdom}\printead[presep={\\}]{e6}}
% \address[D]{School of Computer Science, \orgname{University of Lincoln}, \cny{United Kingdom}\printead[presep={\\}]{e5}}
%\end{aug}

\begin{abstract}
AI-enabled decision support systems (DSSs) increasingly shape how we make decisions, yet their reasoning often remains opaque to the people who rely on them. This paper introduces a novel formalism within computational argumentation designed to make DSSs more transparent and explainable. Our approach represents a domain explicitly through structured argument, attack, and explanation schemes, embedding explainability directly into the design process rather than treating it as an afterthought. We present two algorithms that operationalise this formalism: the first constructs argumentation frameworks and computes acceptable arguments by mapping onto Dung-style semantics, while the second generates natural language explanations for both accepted and defeated arguments and attacks. We prove these algorithms are sound and complete, and demonstrate that the resulting explanations satisfy four desirable criteria from the literature: exhaustivity, selectivity, transferability, and contextuality. The approach is illustrated through two real-world examples, from healthcare (treatment selection) and security (phishing detection), showing how human-aware DSSs can be built to support informed decision-making. 
\end{abstract}


\maketitle
\section{Introduction}
Artificial intelligence~(AI) is increasingly embedded in everyday decision-making, often as a core component of Decision Support Systems~(DSSs). While AI-enabled DSSs can improve the quality and consistency of decisions, they are also attracting scrutiny for producing unfair or opaque outcomes~\cite{guidotti2019survey}, particularly where human operators have limited insight into how recommendations are generated. One means of mitigating this is to keep humans meaningfully involved in the decision process through greater transparency and explanation~\cite{miller2019explanation}. This is not merely a design preference: it is often a right. The EU General Data Protection Regulation~(GDPR)~\cite{gdpr} establishes that individuals should be notified when automated decisions are made and given explanations of the reasoning process (Article 15), and that they may contest such decisions (Article 22). Transparency is an important enabler of these rights --- it is far easier to contest a decision if it is clear why it was made --- and existing work shows that providing explanations increases people's perceptions of informational fairness~\cite{schoeffer2022there,yurrita2023disentangling}.

To build AI-enabled DSSs that meet these transparency demands, we turn to computational argumentation~\cite{ArgAI}, a logic-based reasoning methodology in which conclusions are drawn from evidence, and which has a long track record in AI and multi-agent systems. Sklar \textit{et al.}~\cite{argtrust16}, for example, find that examining the arguments behind a recommendation helps build trustworthy autonomous systems, while Leofante \textit{et al.}~\cite{leofante2024contestable} argue that argumentation is uniquely suited to supporting contestability --- the right to challenge and correct AI outputs.

However, existing argumentation-based approaches have a significant limitation. An agent typically constructs an argumentation framework --- a graph in which arguments attack and/or support one another --- from a knowledge base, which can include factual information but also assumptions and rules, both strict and defeasible, for drawing inferences. Such a context-specific graph can be very useful, since human operators can use it to make decisions by considering different organisational needs. Thus, given different sets of preferences, a user could reach different outcomes, each with its own justification. The general approach is to compute a set of acceptable arguments to assist users in making decisions. A user can then inspect this graph to understand which arguments are acceptable. But an acceptable argument carries no information about why it was accepted, nor why competing arguments were rejected~\cite{fan2015explanations,zeng2018context}; this context must be reconstructed by the user from the raw structure of the graph. To supply this missing information, we need a formalism that represents arguments and attacks in a structured way --- and despite the popularity of argument schemes~(AS) and critical questions~(CQs)~\cite{atkinson2007practical,tolchinsky2006increasing,ws-consult} as a means of compactly representing arguments and the reasons they might fail, there is no consensus on how to formally represent these elements, nor on how to systematically construct an argumentation framework from them~\cite{Dung95}. In this paper, we make the following contributions: 

\begin{enumerate}
    \item We define a new formalism, built on argument and attack schemes, that fills this representational gap.
    \item We articulate algorithms that operationalise the formalism and prove their correctness. 
    \item We build explainability into the formalism by design, and prove that the resulting explanations satisfy established criteria from the literature. 
    \item We demonstrate the approach on two real-world examples, from healthcare and security, showing how human-aware DSSs can be built to support informed decision-making.
    \item We also provide an appendix where we formally explore the relationship between our approach and an existing formalism, namely the {\aspic} system~\cite{modgil2013general}.
\end{enumerate}

%(i) we define a new formalism — built on argument and attack schemes — that fills this representational gap; (ii) we articulate algorithms that operationalise the formalism and prove their correctness; (iii) we build explainability into the formalism by design, and prove that the resulting explanations satisfy established criteria from the literature; and (iv) we demonstrate the approach on two real-world examples, from healthcare and security, showing how human-aware DSSs can be built to support informed decision-making. We also formally explore the relationship between our approach and the {\aspic} system~\cite{modgil2013general}.

The rest of the paper is organised as follows. Section~\ref{sec:bg} reviews the necessary background on argumentation frameworks. Section~\ref{sec:metamodel} defines our formalism for arguments and attacks and presents two algorithms that operationalise it. Section~\ref{sec:explanation} reviews the explainable AI literature to identify desirable criteria for explanations, and shows our approach meets them. Section~\ref{sec:running} presents two worked examples, from healthcare and security, to demonstrate applicability. Section~\ref{sec:rw} discusses related work in applications of argumentation, and we conclude with Section~\ref{sec:conc}. Finally, in Appendix~\ref{sec:mappings}, we explore the formal relationship between our approach and the \aspic\ system \cite{modgil2013general} to help clarify how our approach relates to the existing literature.

\section{Background} \label{sec:bg}
In this section we provide the necessary background that is used in this paper. This includes material on \aspic, Dung argumentation frameworks, and argument schemes.

\subsection{{\aspic}} \label{sec:aspic}

\aspic\ is deliberately defined in a rather abstract way, as a system
with a minimal set of features that can capture the notion of
argumentation. This is done with the intention that it can be
instantiated by a number of concrete systems that then inherit all of
the properties of the more abstract system. \aspic\ starts from a
logical language $\lang$ with a notion of negation. A given
instantiation will then be equipped with inference rules, and
\aspic\ distinguishes two kinds of inference rules: strict rules and
defeasible rules. Strict rules, denoted using $\to$, are rules whose
conclusions hold without exception. Defeasible rules, denoted $\To$,
are rules whose conclusions hold unless there is an exception. The language and the set of rules define an \emph{argumentation system}:
\begin{definition}[Argumentation System ($\mathcal{S}$)~\cite{modgil2013general}]\label{def:arg:system} An argumentation system $\mathcal{S}$ is a tuple $\langle \lang, \overline{\cdot}, \Rules, n \rangle$ where: 
	\begin{itemize}
		\item $\lang$ is a logical language.
		\item $\overline{\cdot}$ is a function from $\lang$ to $2^\lang$ , 
		such that for $\phi, \varphi\in\lang$:
		\begin{itemize}
			\item $\varphi$ is a \emph{contrary} of $\psi$ if $\varphi\in\overline{\psi}$, $\psi\not\in\overline{\varphi}$;
			\item $\varphi$ is a \emph{contradictory} of $\psi$ if $\varphi\in\overline{\psi}$, $\psi\in\overline{\varphi}$;
			\item each $\varphi\in\lang$ has at least one contradictory.
		\end{itemize}
		\item $\Rules = \Rules_s \cup \Rules_d$ is a set of strict ($\Rules_s$) and defeasible ($\Rules_d$) inference rules of the form $\phi_1, \ldots, \phi_n \to \phi$ and $\phi_1, \ldots, \phi_n \To \phi$ respectively (where $\phi_i, \phi$ are meta-variables ranging over wff in $\lang$), and $\Rules_s \cap \Rules_d = \emptyset$.
		\item $n : \Rules_d \mapsto \lang$ is a naming convention for defeasible rules.
	\end{itemize}
\end{definition}
The function $\overline{\cdot}$ generalizes the usual symmetric notion of negation to allow non-symmetric conflict between elements of $\lang$. This non-symmetric conflict is captured by the notion of \emph{contrary}. In contrast, the \emph{contradictory} of some $\varphi\in\lang$ has a symmetric conflict with $\varphi$ and so expresses something close to the usual notion of negation. As a result, we denote that $\varphi$ is a contradictory of $\psi$ by ``$\varphi = \neg\psi$''.
Note that, given the characterization of $\overline{\cdot}$, elements in \lang\ may have multiple contraries and contradictories.
The naming convention for defeasible rules is necessary because there are cases in which we want to write rules that deny the applicability of certain defeasible rules. Naming the rules, and having those names be in $\lang$ makes it possible to do this, and the contraries of the rule names are used when writing rules that deny the applicability of those named rules.

An argumentation system, as defined above, is just a language and some rules which can be applied to formulae in that language. To provide a framework in which reasoning can happen, we need to add information that is known, or believed, to be true. In \aspic, this information makes up a \emph{knowledge base}:
\begin{definition}[Knowledge Base~\cite{modgil2013general}] \label{def:aspic:kb}
	A  \emph{knowledge base} $\mc{K}$ is a tuple $\langle \lang, \overline{\cdot}, \Rules, n \rangle$; where $\mc{K} \subseteq \lang$, \mc{K} = $\mc{K}_n \cup \mc{K}_p$ and $\mc{K}_n \cap \mc{K}_p = \varnothing$. $\mc{K}_n$ are the axioms and $\mc{K}_p$ are the ordinary premises.
\end{definition}
%
%\nk{updated}
There is a distinction between the elements of the knowledge base for the same reason that we make the distinction between strict and defeasible rules. We are distinguishing between those elements, axioms and strict rules, that are definitely true and allow truth-preserving inferences to be made, and those, ordinary premises and defeasible rules, that can be disputed.
%Note that Definition~\ref{def:kb} captures our definition of a knowledge base used in this paper. 
Combining the notions of argumentation system and knowledge base gives us the notion of an \emph{argumentation theory}:
\begin{definition}[Argumentation Theory~\cite{modgil2013general}]
	An \emph{argumentation theory} $AT$ is a pair $\langle \mathcal{S}, \mc{K} \rangle$ of an argumentation system $\mathcal{S}$ and a knowledge base $\mc{K}$.
    \label{def:aspic:at}
\end{definition}
We are now nearly ready to define an argument. But first we need to
introduce some notions which can be defined just by understanding that an
argument is made up of some subset of the knowledge base $\mc{K}$, along
with a sequence of rules, that lead to a conclusion. Given this,
$\prem(\cdot)$\ returns the set of all the premises, $\conc(\cdot)$\ returns the
conclusion and $\toprulee(\cdot)$\ returns the last rule in the
argument. $\sub(\cdot)$\ returns all the sub-arguments of a given
argument, that is all the arguments that are contained in the given
argument.
%In addition, given $A' \in \sub(A)$ such that $A'\neq A$, we will say that $A'$ is a \emph{proper sub-argument} of $A$. \ac{We don't make use of the distinction of proper sub-arguments here.}
%
\begin{definition}[ASPIC$^+$ Argument \cite{modgil2013general}]
	\label{def:argument}
	An \emph{argument} $A$ from an argumentation theory $AT = \langle \langle \lang, \overline{\cdot}, \Rules, n \rangle, \mc{K}\rangle$ is:
	\begin{enumerate}
		\item $\phi$ if $\phi \in \mc{K}$ with: $\prem(A)$ = $\{\phi\}$; $\conc(A)$ = $\phi$; $\sub(A)$ = $\{A\}$; and $\toprulee(A)$ = undefined.
		\item $A_1, \ldots, A_n \to\phi$ if $A_i$, $1 \leq i \leq n$, are arguments and there exists a strict rule of the form $\conc(A_1), \ldots, \conc(A_n) \to\phi$ in $\Rules_s$.
		$\prem(A) = \prem(A_1) \cup \ldots \cup \prem(A_n)$; $\conc(A) = \phi$; 
		$\sub(A) = \sub(A_1) \cup \ldots \cup \sub(A_n) \cup \{A\};$ and $\toprulee(A) = \conc(A_1), \ldots, \conc(A_n) \to\phi$.
		\item $A_1, \ldots, A_n \To \phi$ if $A_i$, $1 \leq i \leq n$, are arguments and there exists a defeasible rule of the form \mbox{$\conc(A_1), \ldots, \conc(A_n) \To \phi$} in $\Rules_d$.
		$\prem(A) = \prem(A_1) \cup \ldots \cup \prem(A_n)$; 
		\mbox{$\conc(A) = \phi$}; $\sub(A) = \sub(A_1) \cup \ldots \cup \sub(A_n) \cup \{A\};$ and $\toprulee(A) = \conc(A_1), \ldots, \conc(A_n) \To \phi$.
	\end{enumerate}
	%We write \args{AT} to denote the set of arguments from the theory $AT$.
\end{definition}

Based on Definition~\ref{def:argument}, an argument is either an element of $\mc{K}$, or it is a rule and its conclusion is such that each premise of the rule is the conclusion of an argument. At times we will write an argument $A$ as the tuple $\langle Prem(A),Conc(A) \rangle$. We write $\mathcal{A}_{AT}$ to denote the set of all arguments $A$ that can be constructed from an argumentation theory $AT$. It will often be unambiguous which $AT$ the arguments in a given $\mathcal{A}_{AT}$ are constructed from, because we are only dealing with a single $AT$, in which case we may write $\mathcal{A}$ to denote all the arguments constructed from it.

%\nk{updated}
%\textit{Attacks. } 
An argument can be attacked in three ways: on its ordinary premises, on its conclusion (either final or intermediate), or on its defeasible inference rules. 
%These three kinds of attack are called \emph{undermining}, \emph{rebutting} and \emph{undercutting} attacks, respectively. 
%
\begin{definition}[ASPIC$^+$ Attack \cite{modgil2013general}]\label{def:aspic:attack}
	An argument $A$ \emph{attacks} an argument $B$ iff $A$ undermines, rebuts or undercuts $B$, where:
	\begin{itemize}
		\item $A$ \emph{undermines} $B$ $($on $B')$ iff $\conc(A) \in \overline{\phi}$ for some $B'=\phi \in \prem(B)$ and $\phi \in \mc{K}_p$.
		\item $A$ \emph{rebuts} $B$ $($on $B')$ iff $\conc(A) \in \overline{\phi}$ for some $B' \in \sub(B)$ of the form $B''_1, \ldots , B''_n \To \phi$.
		\item $A$ \emph{undercuts} $B$ $($on $B')$ iff $\conc(A) \in \overline{n(r)}$ for some $B' \in \sub(B)$ s.t. $\toprulee(B')$ is a defeasible rule $r$.
		%\ac{Removed the last part, which was not necessary, and was not introduced in the AIJ or the Arg&Comp paper by Prakken & Modgil}
		%of the form $\phi_1, \ldots, \phi_n \To \phi$.
	\end{itemize}
	%We denote ``$A$ attacks $B$'' by $(A, B)$.
\end{definition}
Thus from a given argumentation theory $AT$, \aspic\ allows us to construct a set of arguments $\mathcal{A}_{AT}$ and establish all the attacks between the members of  that set, that is the set of all the pairs $(A, B)$ where $A, B\in \mathcal{A}_{AT}$ such that $A$ attacks $B$. We denote this set of all $(A, B)$ as $\mathcal{C}_{AT}$. As for sets of arguments, where there is no ambiguity about the argumentation theory, we may denote this set $\mathcal{C}$.

\subsection{Dung Argumentation Frameworks}
In a Dung abstract argumentation framework~\cite{Dung95}, the idea is to represent arguments as nodes, and attacks among them with arrows in a directed graph; it is abstract in the sense that the internal structure of arguments and attacks is not defined. 
%This is captured in Definition~\ref{def:dungaf}.

\begin{definition}[Dung Argumentation Framework, Dung AF \cite{Dung95}]
\label{def:dungaf}
A Dung AF is a tuple~$\langle \mathcal{A'},\mathcal{C'}\rangle$, where $\mathcal{A'}$ is the set of arguments and  $\mathcal{C'}\subseteq \mathcal{A'}\times\mathcal{A'}$ is 
a relation such that for $a$ and $b$, $(a,b)\in \mathcal{C'}$ iff \{$a,b$\}$\subseteq \mathcal{A'}$ and $a$ attacks $b$.
\end{definition} 

Given a Dung AF, it is typical to evaluate it by computing the acceptable arguments according to the chosen Dung semantics~\cite{baroni2011introduction,Dung95}. We start with the idea that $E \subseteq A$ is \emph{conflict free} iff
$\forall X, Y \in E$, $(X, Y ) \not\in \mathcal{C}$. Then we can define:
\begin{definition} \label{def:semantics}
Let $(\mathcal{A}, \mathcal{C})$ be an AF. For any $X \in A$, $X$ is \emph{acceptable} with respect to some set of arguments $E \subseteq A$ iff $\forall Y$ such that $(Y, X) \in \mathcal{C}$ implies $\exists Z\in E$  such that $(Z, Y ) \in C$. Let $E \subseteq A$ be conflict free. Then:
\begin{itemize}
\item $E$ is an admissible extension iff $X \in E$ implies $X$ is acceptable w.r.t. $E$;
\item $E$ is a complete extension iff $X \in E$ whenever $X$ is acceptable w.r.t. $E$;
\item $E$ is a \emph{preferred} extension iff it is a set inclusion maximal complete extension;
\item $E$ is the \emph{grounded} extension iff it is the set inclusion minimal complete extension;
\item $E$ is a stable extension iff it is preferred and $\forall Y \not\in E$, $\exists X \in E$ s.t. $(X, Y ) \in \mathcal{C}$.
\end{itemize}
\end{definition}

Other semantics exist, but we will not discuss them here. 
The grounded semantics is sceptical in the sense that arguments are only in the grounded extension if they cannot be rejected for any reason; whereas mutually exclusive alternative arguments can be in different extensions when using preferred semantics. The arguments in any extension under a given semantics are formally acceptable in terms of the definition above, and, more informally, are the ones that can be considered to hold for the AF. As a result, we can consider the ``solution'' to an AF under a chosen semantics to be the set(s) of acceptable arguments that make up the extensions.

Given an \aspic\ argumentation theory $AT$, the set of arguments $\mathcal{A}_{AT}$ and the set of attacks $\mathcal{C}_{AT}$ that can be computed from it, a Dung argumentation framework can be formed, and evaluated as above. As such, Dung's abstract argumentation framework can be considered a language for reasoning about an \aspic\ argumentation theory. Given an $AT$, we establish $\mathcal{A}_{AT}$ and $\mathcal{C}_{AT}$, map these to the $\mathcal{A'}$ and $\mathcal{C'}$ of a Dung AF, use the various mechanisms established for Dung systems to identify which arguments in $\mathcal{A'}$ are acceptable, and then map back to $\mathcal{A}_{AT}$ to know which $A \in \mathcal{A}_{AT}$ are acceptable.

In a similar vein, we can consider \aspic\ to be a language in which a Dung argumentation framework can be implemented. Given a particular $\mathcal{A'}$ and $\mathcal{C'}$, we could identify an $AT$ such that there is a one to one mapping between the elements of $\mathcal{A}_{AT}$ and $\mathcal{A'}$, and for every $(a, b)\in \mathcal{C'}$, there is an attack in $\mathcal{C}_{AT}$ between the $A$ that corresponds to $a$ and the $B$ that corresponds to $b$. 

In both cases, we have two ways of describing the world, two ways that differ in the level of detail that they capture. The remainder of this paper deals with another way of describing the world, at a level of detail that is somewhere between an \aspic\ $AT$ and a Dungian $AF$. As we show in Appendix~\ref{sec:mappings}, just as an $AF$ can be represented in \aspic, one can also represent an \aspic\ $AT$ by using our proposed formalism.

\subsection{Argument Schemes}

%\sdpm{I think we need a short introduction to what argument schemes are.}

In everyday conversations, arguments are generally used to advocate for or assert a conclusion based on premises presented as evidence. These arguments do not always conform to the formal structures typically associated with deductive or inductive reasoning. Instead, they are often referred to as “plausible” or “presumptive” indicating that they are only tentatively or provisionally accepted, even when they are accurate \cite{walton1992plausible}. Argument schemes are inference structures that enable the identification and evaluation of common types of presumptive argumentation in everyday discourse \cite{walton1996argument}. Each argument scheme is characterized by a unique set of critical questions (CQs), rendered as attacking arguments, whose purpose is to establish the validity of the scheme instantiations (which can then be evaluated by semantically computing their acceptability) \cite{castagna2024computational}.
Although the literature presents diverse classification systems for argument schemes (e.g., \cite{walton2008argumentation,walton2015classification,wagemans2016constructing}), they all share the idea that such schemes constitute reasoning patterns that may be harnessed to structure natural language text into rational and coherent arguments, thus generating systematic elements of dialogue.

\section{Representing Argumentation Frameworks}\label{sec:metamodel}
%\nk{updated}

This section contains the first contribution of this paper, which is a high-level formal representation of an argumentation framework. This representation is constructed solely from schemes~(argument, attack and explanation). We show that: (i) we can map directly from the instantiation of schemes into Dung frameworks; (ii) we can compute the extensions of the relevant Dung frameworks from this mapping; and (iii) this computation is sound and complete with respect to the Dung frameworks. The proposed approach adds \textit{explainability by design}, since explanation schemes are part of the model, thus allowing domain-specific explanations to be easily generated to explain why a particular argument and/or attack exists in an argumentation framework. Later we will see how this representation can itself be represented in \aspic.
%\nkm{I updated this intro and kept it more generic scheme-level}

In real-world settings, developers may find it easier to work with an abstract representation to define their domain-specific needs (instead of dealing with the complexity of a symbolic language). Furthermore, applications from various domains can share this unified representation. Since the domain-specific knowledge is not embedded in the implementation but is part of the design process, our approach permits a domain to be defined in an abstract manner in which knowledge can be easily shared with other parties. %Finally, 

%It is important to have an explicit representation of a model to explain the decisions it makes in a transparent manner. Especially in DSSs, the focus is on a heterogeneous ecosystem where many AI systems interact with each other. In such a complex system, our methodology would be very useful since it would give us means to explain decisions made by heterogeneous ecosystems. 

\subsection{A Novel Formalism for Argumentation}
%\nk{updated}
We start by capturing the semantics of an argument scheme in Definition~\ref{def:as}.  The premises and the conclusion are sentences that can be represented in a logical language, which we denote as $\mathcal{L}_{AS}$\footnote{This is distinct from, but similar to, the language of {\aspic}. As we will see later on, we can capture our representation in \aspic, though we are not limited to using \aspic.}. Each of the sentences that makes up our representation of an argument scheme includes variables, which are instantiated with elements of $\mathcal{L}_{AS}$. 

\subsubsection{A Schematic Approach to Define Arguments, Attacks and Explanations}
~\\

We give an example of an argument scheme from the medical domain, \textit{Argument Scheme for a Proposed Treatment} (ASPT)---adapted from~\cite{ws-consult}---, in Table~\ref{table:as}. ASPT supports offering a possible treatment \texttt{TR} at the current treatment step \texttt{S}, given the patient's treatment goal \texttt{G}. 
%In the remaining of the paper, we will use the auxiliary function $\mathsf{Var}$(${as}$) to refer to the set of variables used in $as$. Note that $p_i.\mathsf{var}$ will refer to the set of variables used in the \textit{i}th premise. 

\begin{definition}[Argument Scheme]\label{def:as}
An argument scheme \texttt{as} is a tuple $\langle P, c, V \rangle$, where $P$ is a set of premises, $c$ is the conclusion, and $P \cup $\{c\} $\subseteq \mathcal{L}_{AS}$. $V$ is the set of variables used in \texttt{as} s.t. $V \subseteq \mathcal{L}_{AS}$. $\texttt{as}.P$, $\texttt{as}.c$ and $\texttt{as}.V$ will denote the set of premises, the conclusion and the set of variables of a specific argument scheme \texttt{as}. $AS$ will denote the set of all argument schemes.
\end{definition} 
%\nkm{for variables in V, language is also subsumed in L\_as?}

\begin{table} [htb]
    \centering
    \caption{Argument Scheme for a Proposed Treatment (ASPT) adapted from~\cite{ws-consult}}\label{table:as}
    \begin{tabular}{l} 
      \toprule
      \textbf{ASPT}=$\langle \{p_1,p_2,p_3\}, c, \{\texttt{G}, \texttt{TR}, \texttt{S}\} \rangle$\\ \midrule
      %\\
      \textit{$p_1$:} Bringing about \texttt{G} is the goal\\
      \textit{$p_2$:} Treatment \texttt{TR} promotes the goal \texttt{G} \\
      \textit{$p_3$:} Treatment \texttt{TR} is indicated at step \texttt{S} \\
      \par\noindent\rule{6cm}{0.4pt}\\
      \textit{ $c$:} Treatment \texttt{TR} should be offered\\
      \bottomrule
    \end{tabular}
\end{table}

An argument scheme can be associated with a set of critical questions (CQs). In early work, for example that of Walton~\cite{walton2015classification}, critical questions associated with argument schemes were simple questions to challenge a particular argument, and provide reasons why that  argument scheme might not generate arguments. %Hence, an argument, which is an instantiation of an argument scheme (Definition~\ref{def:asi}), is subject to these CQs. 
In contrast, we define CQs as argument schemes themselves, as suggested by Prakken and Tolchinsky~\cite{prakken2013formalization,tolchinsky2006increasing} amongst others. We believe that there are computational advantages to representing CQs in a structured manner as argument schemes. In particular, rather than having CQs prevent the creation of arguments when the critical conditions hold, representing CQs as argument schemes means that the criticisms become arguments which can be weighed against the arguments generated by the relevant scheme. These CQ-derived arguments can then be treated exactly like all other arguments, and run through the same inference process to decide which arguments are acceptable. As we will see later, when the CQ-derived arguments prevail, we can explain why this is the case. We do not consider CQs to be part of a given argument scheme; keeping them separate allows a given CQ to be shared by multiple argument schemes. Therefore, we define a function to associate an argument scheme with a set of argument schemes as captured in Definition~\ref{def:ascq}.
\begin{definition}[Critical Questions of an Argument Scheme]\label{def:ascq}
$ASCQ: AS \to 2^{AS}$, is a function mapping from an argument scheme to a set of argument schemes that represent the CQs of an argument scheme. ASCQ must be acyclic.
\end{definition}

%%% attacks
Attacks among arguments are critical components of argumentation. In early works, attacks were defined syntactically, with an attack being between a formula and its negation.
As described above, {\aspic} generalises this idea with the notion of contraries and contradictories which define the set of formulae that conflict with a given formula~\cite{modgil2013general}. While modelling well-known attacks like those from {\aspic} is important, we introduce attack schemes (Definition~\ref{def:ats}) to: (i) provide flexibility to capture all the ways in which an attack may arise between two arguments, and (ii) explain the existence of attacks among arguments. 

\begin{definition}[Attack Scheme]\label{def:ats}
An attack scheme $\texttt{ats}$ is a tuple $\langle$ (${n_{AS}}_1, {n_{AS}}_2$), $P$, c, V $\rangle$, with $P, \{c\} , V$ $\subseteq \mathcal{L_{AS}}$; where $P$ is a set of premises, $c$ is the conclusion of the form `$[{n_{AS}}_1]arg$ attacks $[{n_{AS}}_2]arg$'. ${n_{AS}}_1$ refers to the name of the first argument scheme, whereas ${n_{AS}}_2$ is the name for the second argument scheme. $[{n_{AS}}_i]arg$ defines an argument that is instantiated according to a particular scheme named $n_{AS_i}$~(Definition~\ref{def:arg}). $\texttt{ats}.P$, $\texttt{ats}.c$ and $\texttt{ats}.V$ will denote the set of premises, the conclusion and the set of variables of a specific attack scheme $\texttt{ats}$. $ATS$ will denote the set of all attack schemes.
\end{definition}

For simplicity, we define two naming functions $n_{AS}: AS \mapsto \mathcal{L}_{AS}$ and $n_{ATS}: ATS \mapsto \mathcal{L}_{AS}$, which provide names for argument and attack schemes respectively. We will refer to schemes with their names (e.g. ASPT). 

\begin{definition}[Explanation Scheme]\label{def:expl}
An explanation scheme $\texttt{es}_{ug}$ is a tuple $\langle c, V \rangle$, where $c$ is a conclusion, $V$ is a set of variables s.t. $c, V \subseteq \mathcal{L}_{AS}$, and $ug$ is a specific user group. $\texttt{es}_{ug}.c$ and $\texttt{es}_{ug}.V$ will denote the conclusion and the set of variables of a specific explanation scheme $\texttt{es}_{ug}$. $ES$ will denote the set of all explanation schemes.
\end{definition} 

Definition~\ref{def:expl} captures the idea of an explanation scheme, which explains an argument or attack once the associated scheme is instantiated. A given scheme might have different explanations in different contexts~\cite{ijcai-17-ci,zeng2018context} that also account for the end-user's knowledge, understanding capability, and clarification needs. People with diverse backgrounds interact with systems; hence, explanations could also be personalised according to individual needs. Instantiating the variables of an explanation scheme, and selecting the natural-language snippet most relevant to the situation, makes explanations highly versatile.
For example, patients and healthcare professionals may see different explanations for the same set of arguments and attacks concerning a medical decision. Hence, in our formalism, an explanation scheme can be defined for different user groups --- by setting the $ug$ parameter\footnote{For simplicity, here we assume that each scheme is associated with a single explanation scheme; and $ug$ parameter is dropped in our notation.}. For example, we define the explanation scheme for ASPT as: $\texttt{es}^{aspt} = \langle $\textit{``Treatment TR should be considered at step S as it promotes the goal of G''}, $\{TR,S,G\}$$\rangle$. We also define a function $ex: \{AS\cup ATS\} \mapsto 2^{ES}$ where each argument and attack scheme is associated with a set of explanation schemes (e.g. $ex(ASPT)=\{es^{aspt}\}$).

%\footnote{A given scheme might have different explanations in different contexts~\cite{ijcai-17-ci,zeng2018context} that also account for the end-user's knowledge, understanding capability, and clarification needs. People with diverse backgrounds interact with systems; hence, explanations could also be personalised according to individual needs. That is to say, the possibility of instantiating the explanation schemes' variables while harnessing the natural language snippet most relevant to the specific circumstance allows for great versatility of explanations. For example, patients and healthcare professionals may see different explanations for the same set of arguments and attacks concerning a medical decision. 
%To clarify, let us consider an instance of an explanation for ASPT (Table \ref{table:as}): \textit{‘‘As a first step, ibuprofen should be taken since it promotes the goal of reducing headaches''}. This example accounts for an average layperson's medical knowledge (since it does not employ particular technical terms) and the circumstance of not having other similar drugs (e.g. paracetamol) within reach.
%For simplicity, however, \sdp{here} we assume that each scheme is associated with a single explanation scheme.%, leaving the question of handling context-specific explanations for future work.
%}

We are now ready to introduce a schematic approach to define a knowledge base~(Definition~\ref{def:kb}). Inspired by Definition~\ref{def:aspic:kb}, our definition  consists of schemes for arguments, attacks and explanations together with functions to associate schemes among each other. As in Definition~\ref{def:aspic:kb}, SKB can include axioms and ordinary premises. 

\begin{definition}[Scheme Knowledge Base (SKB)]\label{def:kb}
	$SKB$ is a tuple $\langle $$\mathcal{L}_{AS}$, $AS$, $ATS$, $ES$, $ASCQ, ex\rangle$, where $SKB \subseteq \mathcal{L}_{AS}$.
\end{definition}

\subsubsection{Instantiations of Arguments, Attacks and Explanations}
~\\
Schemes can be instantiated to generate arguments, attacks and explanations according to ground terms that exist in the SKB~(Definition~\ref{def:kb}). For example, all the variables in an argument scheme can be instantiated to form ground terms to construct arguments~(Definition~\ref{def:arg}), which we will call AS arguments to distinguish them from arguments in other formalisms. Given an SKB, an argument is thus a pair of the premises and conclusion of an instantiated argument scheme. In the remainder of the paper, the subscript \textit{i} will be used to refer to a particular instance~(e.g.~$arg_{i}$). We will use the notation [{\texttt{as}}] to refer to the argument \emph{type} of $[\texttt{as}]arg_{i}$. In other words, the type of an argument is the scheme from which the argument was generated.

\begin{definition}[AS Argument]\label{def:arg}
$[\texttt{as}]arg_{i} = \langle \mathsf{Prem}({\texttt{as}}), \mathsf{Conc}({\texttt{as}}) \rangle$ is the argument corresponding to the argument scheme instantiation ${\texttt{as}}$. $[\texttt{as}]arg_i.v$ denotes the value assigned to the variable $v$, where $v \in \texttt{as}.V$. $\mathcal{A}$$_{SKB}$ defines the set of arguments associated with a given SKB.
\end{definition}

Definition~\ref{def:arg} can be used to represent minimal arguments, where a conclusion is directly derived from a set of instantiated premises. However, a premise could also be the conclusion of another argument. In other words, a conclusion may only be reached as a result of inference chaining. To support this, we define the function $\mathit{SubArg}$ to represent the subsuming relations among arguments. Subsuming relations will become important during the generation of explanations capturing various types of details according to the user needs\footnote{We will demonstrate this by applying our formalism to an example in Section~\ref{sec:phishing}.}. Note that this definition describes a weaker form of subargument than that of {\aspic}~\ref{def:argument}, in which arguments can be constructed by chaining rules. We made this choice to keep the formalism minimal and to allow it to be operationalised efficiently. 
%In Section~\ref{sec:mappings}, we also define a mapping from ASPIC+ framework to our formalism, where we can translate ASPIC+ arguments to our formalism without losing any information.  

%\nk{updated}
\begin{definition}[SubArg]\label{def:subarg}
$\mathit{SubArg}(a) = \{ x | x \in \mathcal{A}_{SKB}, x.\mathsf{conc} \in a.\mathsf{prem} \}$, where $a$ is an argument (i.e. $a \in \mathcal{A}_{SKB}$) and $\mathit{SubArg}$ is a function that returns the set of sub-arguments of a given argument $a$. 
\end{definition} 

Definition~\ref{def:attack} captures the idea of an attack, which is constructed when an attack scheme is instantiated. This new representation allows for specific, domain dependent, forms of attack, such as drug contraindications or the guideline conflicts of \cite{ZAMBORLINI201778}, as well as domain-independent attacks, such as undercuts. Hence, this definition captures attacks by defining their internal structures through schemes as opposed to attacks constructed based on Definition~\ref{def:aspic:attack}.
%Thus, given a specific knowledge base SKB we can establish a set of attacks specific to that SKB, which we will write as~$\mathcal{C}_{SKB}$.

% %
\begin{definition}[Attack]\label{def:attack}
$[\texttt{ats}]att_{i} = \langle \mathsf{Prem}({\texttt{ats}}), \mathsf{Conc}({\texttt{ats}}) \rangle$ is the attack corresponding to the attack scheme instantiation ${\texttt{ats}}$. $[\texttt{ats}]att_i.v$ denotes the value assigned to the variable $v$, where $v \in \texttt{ats}.V$. $\mathcal{C}_{SKB}$ defines the set of attacks associated with a given SKB.
\end{definition} 
%

%and we can define another kind of argumentation framework made up of these attacks and the arguments from $SKB$. This is the argumentation framework that is specific to a given $SKB$ of schemes.}

%\nk{updated}
%Now that we defined arguments, we can introduce attack schemes to define attack relations between arguments. 
Table~\ref{table:att_schemes} shows two attack types. In Table~\ref{table:t1}, we provide the attack scheme $T_{cq}$ to represent an undercutting attack between two arguments, where the argument scheme $x$ is a critical question of $y$. Table~\ref{table:alt} gives an example of a domain-specific attack scheme, where an attack exists between two arguments because two treatments promoting the same goal are alternatives to each other. 

%Note that an attack scheme instantiation is similar to an argument scheme instantiation~(Definition~\ref{def:asi}).

\begin{table}[htb]
  \caption{The attack schemes $T_{cq}$ and ALT. Our formalism can be used to define attacks by specifying the internal structure of attacks. This information will be used to provide rich explanations about decisions being taken to ensure transparency. }\label{table:att_schemes}
  \begin{subtable}[t]{\linewidth}
    \centering
    \caption{An undercutting attack scheme}\label{table:t1}
    \begin{tabular}{l} 
    \toprule
    \textbf{$T_{cq}$=}$\langle ($${n_{AS}}_1=$$x$, ${n_{AS}}_2=$$y$), $\{p_1, p_2, p_3\}, c,\{\}\rangle$\\ \midrule
    %\\
    \textit{$p_1$:} $[x]arg$ $\in \mathcal{A}_{SKB}$\\
    \textit{$p_2$:} $[y]arg$ $\in \mathcal{A}_{SKB}$\\
    \textit{$p_3$:} $x$ $\in$ $ASCQ(y)$ \\
    \par\noindent\rule{6cm}{0.6pt}\\
    \textit{ $c$:} $[x]arg$ attacks $[y]arg$\\ 
    \bottomrule
    \end{tabular}
  \end{subtable}%
  \newline ~\\
  \begin{subtable}[t]{\linewidth}
    \centering
    \caption{A domain-specific attack scheme between two ASPT Arguments}\label{table:alt}
    \begin{tabular}{l} 
        \toprule
        \textbf{ALT}=$\langle ($${n_{AS}}_1=$`${aspt}$', ${n_{AS}}_2=$`${aspt}$'),  $\{p_1$-$p_5\}, c, \{\texttt{S}\} \rangle$\\ \midrule
        \textit{$p_1$:} $[{aspt}]arg_1$ $\in \mathcal{A}_{SKB}$\\
        \textit{$p_2$:} $[{aspt}]arg_2$ $\in \mathcal{A}_{SKB}$\\
        \textit{$p_3$:} $[{aspt}]arg_1$.$TR$ is offered at step $S$ \\
        \textit{$p_4$:} $[{aspt}]arg_2$.$TR$ is offered at step $S$ \\
        \textit{$p_5$:} $[{aspt}]arg_1$.$TR$ is an alternative to $[{aspt}]arg_2$.$TR$\\
        \par\noindent\rule{6cm}{0.4pt}\\
        \textit{ $c$:} $[{aspt}]arg_1$ attacks $[{aspt}]arg_2$\\ 
        \bottomrule
      \end{tabular} 
  \end{subtable}
\end{table}

%explanations
We build explanations from explanation schemes similar to arguments and attacks~(Definition~\ref{def:expli}). For example, $\langle $\textit{``Treatment $d$ should be considered at step 1 as it promotes the goal of reducing blood pressure.''}$\rangle$ could be an instantiation of $\texttt{es}^{aspt}$.

%Each variable in the explanation text ($E.t$) is replaced by a ground term found in the argument (attack) scheme instantiation, giving us Definition~\ref{def:expli}. 
%An explanation for an ASPT argument can be represented as: $\langle e_1, \langle\{\prop{goal}(rbp), \prop{promotes}(d,rbp), \prop{indicatedAt}(d,s1)\}, \prop{offer}(d)\rangle \rangle$. In this case, $e_1.t$ will become \textit{``Treatment $d$ should be considered at step 1 as it promotes the goal of reducing blood pressure.''}
%
\begin{definition}[Explanation]\label{def:expli}
$[\texttt{es}]exp_{i} = \langle \mathsf{Conc}({\texttt{es}}) \rangle$ is the explanation corresponding to the explanation scheme instantiation ${es}$. $[\texttt{es}]exp_i.v$ denotes the value assigned to the variable $v$, where $v \in \texttt{es}.V$.
%An explanation is a tuple $\langle E, [AS]{arg}_i \rangle$, where $E$ is an explanation template of the argument scheme $AS$, $[AS]{arg}_i$ is an acceptable argument (Definition~\ref{def:eval}); and for each variable $v \in E.t$, $E.t\{v \mapsto \mathsf{Gr}$(${AS}_i)(v)\}$.
\end{definition}

\subsubsection{SKB-based AFs and their Evaluation via Dungian AFs}

\begin{definition}[SKB-based Argumentation Framework~($AF_{SKB}$)]
\label{def:arggraph}
$AF_{SKB}$ is a tuple $\langle \mathcal{A}_{SKB},\mathcal{C}_{SKB}\rangle$, where $\mathcal{A}_{SKB}$ and  $\mathcal{C}_{SKB}$ are, respectively, the set of arguments~(Definition~\ref{def:arg}) and the set of attacks~(Definition~\ref{def:attack}) from that $SKB$. 
%The mapping to a Dung AF $\langle \mathcal{A'},%\mathcal{R'}\rangle$ is as follows:
%\begin{itemize}
%\item 
%$\mathcal{A'}=\mathcal{A}$; $\mathcal{R'}= \{(\mathsf{Prem}(r)[0], \mathsf{Prem}(r)[1]) \mid r \in \mathcal{R}\}$.
%%\item 
%\end{itemize}
\end{definition}

To be of practical use, we will need some mechanism to infer from the $\mathcal{A}_{SKB}$ and  $\mathcal{C}_{SKB}$ which arguments we should accept.
In this paper, we make use of Dung's abstract argumentation approach~\cite{Dung95}, captured in Definition~\ref{def:dungaf}\footnote{Note that Dung's semantics are not the only evaluation mechanism compatible with our approach. We could, for example, recognise support between arguments and use the mechanisms of bipolar argumentation \cite{cayrol2005acceptability,cayrol2009bipolar} to establish acceptable arguments.}. As we will see below, we can map $\mathcal{A}_{SKB}$ and  $\mathcal{C}_{SKB}$ into a Dung AF~(Algorithm~\ref{alg:mapping}) and then exploit the evaluation mechanisms that work for Dungian systems. In Algorithm~\ref{alg:mapping}, we translate an $AF_{SKB}$ to a Dungian AF~(Definition~\ref{def:dungaf}). The algorithm takes one input, $\mathit{af}_{skb}$, which is an argumentation framework based on an SKB~(Definition~\ref{def:arggraph}). The algorithm returns the corresponding Dung framework~($\mathit{af}_{dung}$), a mapping between Dung and SKB-based arguments~($map_A$) and a mapping between Dung and SKB-based attacks~($map_C$). The sets of arguments and attacks for the Dung AF are initialised as empty sets. The mappings are also initialised as empty sets~(line 1). 
\textsc{DungArg} is a function that initiates a new Dungian argument, whereas \textsc{DungAttack} function initiates an attack between two existing Dungian arguments. Each $\mathit{af}_{skb}$ argument is initialised as a Dung argument, which is then added to the list of Dung arguments. $map_A$ is updated to keep the mappings between Dung and SKB-based arguments~(lines 2-5). Each $af_{skb}$ attack is used to retrieve relevant Dung arguments. $\mathsf{Prem}(c)_1$ denotes the first premise of $c$, which refers to the argument that the attack originates from; whereas $\mathsf{Prem}(c)_2$ refers to the argument that is attacked. \textsc{GetDungArg} function takes the map of arguments, and these two arguments to retrieve the corresponding Dungian arguments. A Dung attack is then created among these arguments, which is then added to the list of Dung attacks. $map_C$ is updated to keep the mappings between Dung and SKB-based attacks~(lines 6-11). The algorithm then returns the corresponding Dungian AF along with the mappings between two argumentation frameworks. 

\begin{algorithm}[htb]
\caption{\textsc{AFsMapping($\mathit{af}_{skb}$)}} \label{alg:mapping}
\textbf{Input:} {$\mathit{af}_{skb}$, a scheme-based argumentation framework} \\
\textbf{Output:}  {$\mathit{af}_{dung}$, a Dung framework}\\
\textbf{Output:}  {$map_A$, a set of Dung and SKB-based argument pairs}\\
\textbf{Output:}  {$map_C$, a set of Dung and SKB-based attack pairs}
\begin{algorithmic}[1]
%\Require {$SKB$, the scheme knowledge base}
%\Require {$\mathcal{X} \gets SKB.AS$, the set of argument schemes}

\State $\mathit{af}_{dung}.\mathcal{A'} \gets \{\}$, $af_{dung}.\mathcal{C'} \gets \{\}$, $map_A \gets \{\}$, $map_C \gets \{\}$

\ForAll {$arg$ in $\mathit{af}_{skb}.\mathcal{A}$} \Comment{Mapping arguments between frameworks}
    \State $a' \gets \Call{DungArg}$
    \State $\mathit{af}_{dung}.\mathcal{A'} \gets \mathit{af}_{dung}.\mathcal{A'} \cup a'$
    \State $map_A \gets map_A \cup (a',arg)$
\EndFor

\ForAll {$c$ in $\mathit{af}_{skb}.\mathcal{C}$} \Comment{Mapping attacks between frameworks}
    \State $a'_1 \gets \Call{getDungArg}{map_A, \mathsf{Prem}(c)_1}$
    \State $a'_2 \gets \Call{getDungArg}{map_A, \mathsf{Prem}(c)_2}$
    \State $c' \gets \Call{DungAttack}{a'_1,a'_2}$
    \State $\mathit{af}_{dung}.\mathcal{C'} \gets af_{dung}.\mathcal{C'} \cup c'$
    \State $map_C \gets map_C \cup (c',c)$
\EndFor

\State \Return $\mathit{af}_{dung}$, $map_A$, $map_C$

\end{algorithmic}
\end{algorithm}

%
% \begin{myprop}[Mapping from $AF_{SKB}$~(Definition~\ref{def:arggraph}) to Dung AF~(Definition~\ref{def:dungaf})]
% Let $\mathcal{A_{SKB}}=\{arg_1, arg_2, \dots , arg_n\}$ and $\mathcal{A'}=\{a_1, a_2, \dots , a_n\}$. The mapping from an $AF_{SKB}$ $\langle \mathcal{A}_{SKB},\mathcal{C}_{SKB}\rangle$ to a Dung AF $\langle \mathcal{A'},\mathcal{C'}\rangle$ is defined as follows:

% $\mathcal{A'}=\mathcal{A_{SKB}}$, where $a_i=arg_i$; such that $i \in \{1, 2, \dots,n\}$; 

% $\mathcal{C'}= \{(\mathsf{Prem}(r)_1, \mathsf{Prem}(r)_2) \mid r \in \mathcal{C_{SKB}}\}$.

% \label{def:map}
% \end{myprop}

Having defined how to translate $AF_{SKB}$ into a Dungian $AF$, we can then use the Dungian notion of acceptability to explain what acceptability in our argument-scheme based approach is. 
%An argument $a \in AF_{SKB}$ is acceptable if it is acceptable in $AF$. 
Just as in Dung systems, what is acceptable depends on the semantics being used, and there will be some number of sets of acceptable extensions.

\begin{mylemma}
If an argument is acceptable in a Dung AF, the mapping of this argument in SKB-based AF is acceptable.
\label{lem:acc_arg}
\end{mylemma}

\begin{proof}
    Let $(\mathcal{A}_{SKB}, \mathcal{C}_{SKB})$ be an $AF_{SKB}$ and $\langle \mathcal{A'},\mathcal{C'}\rangle$ be a Dung AF. By using Algorithm~\ref{alg:mapping}, we can map $(\mathcal{A}_{SKB}, \mathcal{C}_{SKB})$ into $\langle \mathcal{A'},\mathcal{C'}\rangle$, which provides a one-to-one mapping for each SKB-based argument (lines 2-5) and SKB-based attack (lines 6-11). Let $\mathcal{A'}^+$ define the set of acceptable arguments in this Dung AF based on a chosen semantics~(Definition~\ref{def:semantics}). $\mathcal{A'}^+$ can easily be computed based on $af_{dung}$ that is returned by Algorithm~\ref{alg:mapping}. $map_A$ can then be used to retrieve SKB-based arguments that are mapped to Dungian arguments in $\mathcal{A'}^+$. This set is the set of acceptable arguments in $AF_{SKB}$~($\mathcal{A_{SKB}^+}$).
\end{proof}

%\begin{definition}[Acceptable Argument in $AF_{SKB}$]

%For any $X \in A$, $X$ is \emph{acceptable} with respect to some $S \subseteq A$ iff $\forall Y$ such that $(Y, X) \in \mathcal{C'}$ implies $\exists Z\in S$  such that $(Z, Y) \in C$. Let $S \subseteq A$ be conflict free. Then:
%\begin{itemize}
%\item $S$ is an admissible extension iff $X \in S$ implies $X$ is acceptable w.r.t. $S$;
%\item $S$ is a complete extension iff $X \in S$ whenever $X$ is acceptable w.r.t. $S$;
%\item $S$ is a \emph{preferred} extension iff it is a set inclusion maximal complete extension;
%\item $S$ is the \emph{grounded} extension iff it is the set inclusion minimal complete extension;
%\item $S$ is a stable extension iff it is preferred and $\forall Y \not\in S$, $\exists X \in S$ s.t. $(X, Y) \in \mathcal{C}$.
%\end{itemize}
%\end{definition}

Since our formalism provides us with a way to describe arguments and attacks in terms of schemes, we can go beyond Dung to establish the notion of an \emph{acceptable attack}. And we can then identify the scheme that led to  that attack.
This notion of an acceptable attack is captured in Lemma~\ref{lem:acc_att}.
%\nk{updated}

\begin{mylemma}
In an $AF_{SKB}$, an attack is acceptable under a given semantics if the attack relation originates from an acceptable argument under the same semantics.
\label{lem:acc_att}
\end{mylemma}

\begin{proof}
    Let $(\mathcal{A}_{SKB}, \mathcal{C}_{SKB})$ be an $AF_{SKB}$, and $c$ be an attack in $\mathcal{C}_{SKB}$~(i.e. $c$ $\in \mathcal{C}_{SKB}$). Let $arg$ be the argument that the attack $c$ initiates from~(i.e. $\mathsf{Prem}(c)_1$). An attack $c$ is acceptable iff $arg$ is acceptable~(i.e, $arg \in \mathcal{A_{SKB}^+}$), which follows from Lemma~\ref{lem:acc_arg}. $\mathcal{C}_{SKB}^+$ will denote the set of acceptable attacks in $AF_{SKB}$.
\end{proof}

% \begin{definition}[Acceptable Attack in $AF_{SKB}$]\label{def:accatt}
% Let $(\mathcal{A}_{SKB}, \mathcal{C}_{SKB})$ be an $AF_{SKB}$. An attack $r \in \mathcal{C_{SKB}}$ is acceptable iff the argument $arg=\mathsf{Prem}(r)_1$ is acceptable in $AF_{SKB}$~(i.e. $arg \in \mathcal{A_{SKB}^+}$). $\mathcal{C}_{SKB}^+$ will denote the set of acceptable attacks.
% \end{definition} 
%
We distinguish such attacks because we believe that they are key to \emph{explaining} why a particular set of arguments is acceptable and/or defeated. 
More than one extension may hold when evaluating an $AF_{SKB}$ under some semantics such as the preferred semantics.\footnote{Strictly speaking, we do not evaluate $AF_{KB}$ using semantics such as preferred semantics. Rather we evaluate the $AF$ that $AF_{KB}$ maps to under some semantics, and then identify the arguments in $AF_{KB}$ that have been shown to be acceptable in $AF$ under those semantics. However, given the mapping, we hope that the linguistic shortcut is acceptable.} Therefore, each extension will consist of a pair of sets of acceptable arguments and attacks, Corollary~\ref{corol:acc} captures this. % 

\begin{mycorollary}
Given a semantics to evaluate an $AF_{SKB}$, an $AF_{SKB}$ can have multiple extensions, where each extension consists of acceptable sets of arguments and attacks. 
\label{corol:acc}
\end{mycorollary}

\begin{proof}
    Follows from Lemma~\ref{lem:acc_arg} and Lemma~\ref{lem:acc_att}. Let $ACC$ define the set of pairs of acceptable arguments and attacks. Given an $AF_{SKB}$ and a semantics \texttt{s}, the set $ACC$ is defined as $\cup_{i \le N} \{(\mathcal{A}_{SKB}^+, \mathcal{C}_{SKB}^+)_i\}$.  $(\mathcal{A}_{SKB}^+, \mathcal{C}_{SKB}^+)_i$ is the pair of acceptable arguments and attacks in the \textit{i}th extension, where $N$ is the total number of extensions. Note that $ACC = \varnothing$ if $N = 0$.
\end{proof}

% \begin{definition}[Acceptability in $AF_{SKB}$]\label{def:eval}
% Let $ACC(AF_{SKB}, \texttt{s})$ defined as $\cup_{i \le N} \{(\mathcal{A}_{SKB}^+, \mathcal{C}_{SKB}^+)_i\}$, where $\texttt{s}$ is the chosen semantics to evaluate $AF_{SKB}$, and $(\mathcal{A}_{SKB}^+, \mathcal{C}_{SKB}^+)_i$ is the pair of acceptable arguments and attacks in the \textit{i}th extension, and $N$ is the total number of extensions.
% %($A_{arg}, A_{att}$)$ = \langle AF, \mathcal{S}\rangle$ denotes the set of acceptable arguments and attacks where: $\mathcal{S}$ is the chosen semantics to evaluate the argumentation framework $AF$, $A_{arg}$ is the set of acceptable arguments, $A_{att}$ is the set of acceptable attacks.
% \end{definition} 

Now that we have the sets of acceptable arguments and attacks, we can use scheme definitions to give rationales behind the existence of arguments and attacks within the argumentation framework. The basic idea is to map the acceptable arguments and attacks into their \textit{explanation schemes}. We took a similar approach in our earlier work~\cite{extraamas-19} to provide an explanation for winning arguments.

\subsection{Computing Arguments and Extensions} \label{sec:compArg}
Having introduced our representation, we propose the {\sug} algorithm. An agent can employ this algorithm to: (i) generate an argumentation framework from a scheme knowledge base~(Definition~\ref{def:kb}), and (ii) compute extensions under a chosen semantics.
{\sug} thus provides an operational semantics for our system of schemes and critical questions, showing how they translate into arguments and attacks that conform to the proposed formal model. We show that {\sug} is sound, in terms of building correct AFs, and complete, both in terms of building a complete AF, and in terms of returning all acceptable arguments under a given semantics.

\begin{algorithm}[h]
\caption{\sug($\mathcal{X}$, $\mathcal{S}$)} \label{alg:suggest}
\textbf{Input:} {$\mathcal{X}$, the set of schemes of interest} \\
\textbf{Input:} {$\mathcal{S}$, chosen semantics } \\
\textbf{Output:}  {$ACC$, the sets of acceptable arguments and attacks}
\begin{algorithmic}[1]
\Require {$SKB$, the scheme knowledge base}
%\Require {$\mathcal{X} \gets SKB.AS$, the set of argument schemes}

\State $\mathcal{A} \gets \{\}$, $\mathcal{C} \gets \{\}$

\State $I \gets \mathsf{getInstantiableSchemes}(\mathcal{X},SKB)$ 

\ForAll {$i$ in $I$}
\State $x \gets \mathsf{arg}(i.sname, \mathsf{Prem}(i), \mathsf{Conc}(i))$

\State $\mathcal{A} \gets \Call{\extarg}{x, \mathcal{A}}$

\EndFor

\State $K \gets \mathsf{getInstantiableAttSchemes}(\mathcal{A}, SKB)$
\ForAll {$k$ in $K$}
	\State $at \gets \mathsf{att}(k.sname, \mathsf{Prem}(k), \mathsf{Conc}(k))$
	\State $\mathcal{C} \gets \mathcal{C} \cup \{at\}$
\EndFor

\State $AF_{Dung} \gets \mathsf{AFsMapping}(<\mathcal{A}, \mathcal{C}>)$
\State $AF_{Dung}.Args^{+} \gets \mathsf{evalDungAF}(AF_{Dung}, \mathcal{S})$
\State $ACC \gets \mathsf{getAcceptedArgsAttacks}(AF_{Dung}.Args^{+}, \mathcal{S})$

\State \Return $ACC$

\Function{\extarg}{$arg, \mathcal{A}$}
   \State $Q \gets \mathsf{getCQs}(arg.sname)$
    \ForAll {$q$ in $Q$}
             \State $J \gets \mathsf{instantiateScheme}(q.name,SKB)$
            \ForAll {$j$ in $J$}
			    	\State $a \gets \mathsf{arg}(j.sname, \mathsf{Prem}(j), \mathsf{Conc}(j))$
					%\State $r \gets \mathsf{att}(T_{cq}, a, arg)$
					\State $\mathcal{A} \gets \mathcal{A} \cup \{a\}$
					%\State $\mathcal{R} \gets \mathcal{R} \cup \{r\}$
					\State $\mathcal{A} \gets \Call{\extarg}{a, \mathcal{A}}$
			\EndFor
			%\EndIf
	\EndFor
	\State \Return $\mathcal{A}$
\EndFunction
\end{algorithmic}
\end{algorithm}

The {\sug} algorithm requires two inputs: the set of schemes of interest ($\mathcal{X}$) to instantiate arguments and a semantics ($\mathcal{S}$) to compute the extensions in the argumentation framework.
%$\mathcal{X}$ is set as the set of argument and attack schemes to initialise the construction of an AF; therefore, only relevant arguments and attacks are constructed. 
The output of the algorithm is the set of acceptable arguments and acceptable attacks under those semantics. $SKB$ is the scheme knowledge base that includes domain-specific content~(Definition~\ref{def:kb}). The set of arguments ($\mathcal{A}$) and the set of attacks ($\mathcal{C}$) are instantiated as empty sets (line 1). The function $\mathsf{getInstantiableSchemes}$ is used to get the argument schemes in $SKB$ that have ground terms in $SKB$ (line 2). Each such scheme is then translated into an argument $x$~(Definition~\ref{def:arg}), and the set of arguments is updated to include more arguments as a result of applying critical questions (line 5) though the function {\extarg} (lines 14-22). At this point, all possible arguments have been constructed from the argument schemes; in line 6, the instantiable attack schemes are gathered to generate attacks among arguments, and an attack relation is formed and added to the set of attacks (lines 8-9). In other words, for each argument $a$ we use the schemes that relate to it to build all the trees of all arguments that attack it, and all the arguments that attack those arguments constructing the $AF_{SKB}$ of Definition~\ref{def:arggraph}. The auxiliary function $\mathsf{AFsMapping}$ generates a Dung argumentation framework by using the tuple of the sets of arguments and attacks~(Algorithm~\ref{alg:mapping}). At this point, the Dung AF can be fed into a solver that applies the chosen semantics $\mathcal{S}$~(line 11). 
$\mathsf{getAcceptedArgsAttacks}$ makes this call and returns the sets of acceptable arguments and attacks~(line 12)~(Corollary~\ref{corol:acc}).  

%\nk{updated}
The function {\extarg} is described between lines 14 and 22. The inputs are an argument $arg$, and the current set $\mathcal{A}$. Since each argument is constructed according to an argument scheme, the set of CQs are collected in order to challenge the current argument $arg$ (Definition~\ref{def:ascq})(line 15). Each CQ is a scheme to be instantiated (line 17), and an argument is generated accordingly (line 19). The set of arguments is updated~(line 20). Each new argument derived from a CQ can be challenged by other CQs as well, hence {\extarg} is invoked recursively (line 21). This function will add further arguments as long as there are CQs associated with each new argument, building the argument tree as described above. Note that at this point the order in which we ask critical questions is not important, because $SKB$ does not change but the argumentation framework is updated by the construction of new arguments and attacks. The idea is to keep all possible arguments and attacks that are relevant within the argumentation framework. This approach will allow us to prove desirable properties such as soundness and completeness, while providing complete transparency.
%\nk{Propositions 3-4-5 to be checked. I added the 5th one, modified the 4th one.}

\subsection{Soundness and Completeness of {\sug}}
%\nkm{I think we should avoid Aspartix etc at this level. I think there are two things re soundness one about the formalism and the second about the algorithm. 1. Is the translation to $AF_{SKB}$ sound? 2. is evalarg returning the correct set of args (attacks) that are acceptable?}

Given the discussion above, it is straightforward to show that the algorithm is sound in the sense that it only returns arguments that are acceptable:
\begin{myprop}[Soundness]\label{th:soundness1}
Given a scheme knowledge base $SKB$ and a semantics $\mathcal{S}$, the set of arguments returned by {\sug} are the acceptable arguments of the $AF_{SKB}$ that corresponds to $SKB$ under $\mathcal{S}$.
\end{myprop}

\begin{proof}
{\sug} builds all the arguments and attacks from the input $SKB$, since the function $\mathsf{AFsMapping}$ ensures the mapping into a Dung AF as described in Algorithm~\ref{alg:mapping}.  The resulting argumentation framework is evaluated by $\mathsf{evalDungAF}$.
%Immediate from the use of $\mathsf{getAccepted}$ to compute the accepted arguments from $AF$.
Existing tools, such as~\textit{Aspartix}~\cite{egly2008aspartix}, can be used to evaluate a given Dung argumentation framework in a sound manner. In this case, soundness of {\sug} follows from Lemma~\ref{lem:acc_arg} and Lemma~\ref{lem:acc_att}. And, {\sug} returns acceptable arguments, which follows from Corollary~\ref{corol:acc}. 
\end{proof}

\begin{mylemma}[Completeness/$AF_{SKB}$]\label{th:completeness}
Given a scheme knowledge base $SKB$, {\sug} computes a scheme-based argumentation framework that includes all possible arguments and attacks. 
\label{lem:completeness}
\end{mylemma}

\begin{proof}
Assume that $\mathcal{F}_1$ is the complete Dung AF that can be constructed given $SKB$ (Definition~\ref{def:dungaf}). 
%One way of doing this would be using traditional approaches in argumentation; i.e. adopting a logic-based approach. Each argument scheme could be represented as a defeasible rule and added to the knowledge base. $\mathcal{F}_1$ could then be generated based on the information available in the knowledge base. $\mathcal{F}_1$ would include all the possible arguments and attacks. 
When an agent invokes {\sug} each argument scheme in $SKB$ will be instantiated to construct an argument (Definition~\ref{def:arg}). {\extarg} is then invoked recursively to instantiate all the argument schemes and add the resulting arguments to the set of arguments. Hence, all possible arguments will be constructed. $\mathsf{getInstantiableAttSchemes}$ will fetch all possible attacks. As shown in Algorithm~\ref{alg:mapping}$, \mathsf{AFsMapping}$ will then construct a Dung AF, $\mathcal{F}_2$ (Definition~\ref{def:arggraph}). Since there can only exist one Dung AF representing the same information, $\mathcal{F}_1$ and $\mathcal{F}_2$ must be identical. Therefore, {\sug} constructs the complete AF from $SKB$. 
\end{proof}

\begin{mycorollary}[Completeness/Acceptability]\label{th:completeness-acc}
{\sug} returns all the acceptable arguments that are instantiated from an argument scheme in $\mathcal{X}$. {\sug} returns all the acceptable attacks that are instantiated from acceptable arguments, if any.
\end{mycorollary}

\begin{proof}
Follows from Lemma~\ref{lem:acc_arg}, Lemma~\ref{lem:acc_att}, Lemma~\ref{lem:completeness} and Corollary~\ref{corol:acc}. 
\end{proof}

\begin{algorithm}[htb]
\caption{\expaf($\mathcal{A^+},\mathcal{C^+}$)} \label{alg:expaf}
\textbf{Input:} {$\mathcal{A^+}$, the set of acceptable arguments} \\
\textbf{Input:} {$\mathcal{C^+}$, the set of acceptable attacks} \\
\textbf{Output:}  {$E_{arg}, E_{att}$, sets of explanations for arguments and attacks}
\begin{algorithmic}[1]
\Require {$SKB$, the scheme knowledge base}

\State $E_{arg} \gets \{\}$, $E_{att} \gets \{\}$
\State $objects \gets \mathcal{A^+} \cup \mathcal{C^+}$ 

\ForAll {$o$ in $objects$}
    \State $sname \gets o.\mathsf{getSchemeName}(SKB)$
    \State $e \gets \mathsf{getExpScheme}(sname, SKB)$
    \State $exp \gets \mathsf{generateExp}(e,o)$
    
    \If{$o \in \mathcal{A^+}$} \Comment{$o$ is an acceptable argument}
        \State $E_{arg} \gets E_{arg} \cup exp$
    \Else \Comment{$o$ is an acceptable attack}
        \State $E_{att} \gets E_{att} \cup exp$
    \EndIf
\EndFor

\State \Return $E_{arg}, E_{att}$

\end{algorithmic}
\end{algorithm}

\subsection{Generating Explanations}%The ExpAF algorithm}
The next important step is to map acceptable arguments and attacks into explanations in natural language. In this section, we propose the {\expaf} algorithm that conforms to Definitions~\ref{def:expl} and~\ref{def:expli}. The algorithm requires two inputs: the set of acceptable arguments ($\mathcal{A^+}$) and the set of acceptable attacks ($\mathcal{C^+}$). $SKB$ is the scheme knowledge base that includes domain-specific information as before. {\sug} ensures that only relevant arguments and attacks will be constructed. Hence, when an agent provides outputs of {\sug} algorithm as inputs to {\expaf} algorithm, it will get explanations that are relevant to the problem instance.

In line 1, the sets of explanations for arguments and attacks are instantiated as empty sets. $objects$ is the set of all inputs. For each object $o$, $\mathsf{getSchemeName}$ returns the scheme name (line 4), $\mathsf{getExpScheme}$ returns the explanation scheme $e$ (Definition~\ref{def:expl}) (line 5); and the explanation tuple $exp$ (Definition~\ref{def:expli}) is generated by the function $\mathsf{generateExp}$ (line 6). The explanation tuple is added to $E_{arg}$ if $o$ is an acceptable argument; otherwise, $exp$ is added to $E_{att}$. The algorithm returns the explanation sets for each object (line 11).

%\nk{updated}
\begin{myprop}\label{lemma:exp}
{\expaf} always returns explanations for acceptable arguments and attacks, if they exist.
\end{myprop}

\begin{proof}
The input $\mathcal{A^+}$ includes acceptable arguments; for each argument, there will be an instantiated argument scheme~(Definition~\ref{def:arg}), $\mathsf{getSchemeName}$ will return this. Every argument scheme is mapped into an explanation scheme~(Definition~\ref{def:expl}) via the use of the $ex$ function in the formalism. $\mathsf{getExpScheme}$ will retrieve this explanation scheme. For every argument in $AF_{SKB}$, an explanation will also be instantiated based on the explanation scheme~(Definition~\ref{def:expli}), $\mathsf{generateExp}$ will retrieve this explanation. Since {\expaf} conforms to these definitions, it provides an explanation for any acceptable argument. Note that similar reasoning holds for attacks.
\end{proof}

\subsection{Python- and Aspartix-based Implementation}

We have provided an implementation of our proposed approach which is available from the first author's GitLab repository\footnote{\url{https://git.ecdf.ed.ac.uk/nkokciya/explainable-argumentation/}}. Our implementation includes versions of {\sug} and {\expaf} which use explanation schemes to generate textual explanations. Moreover, our implementation provides means to export the generated Dung AF as a graph, which is useful in providing a visual explanation of the constructed arguments and attacks. By running the code, one can get the textual/visual explanations for acceptable arguments and attacks as described in this paper. In our implementation, we make use of \textit{Aspartix}, an answer set programming approach to find the justified arguments of an argumentation framework~\cite{egly2008aspartix}. We use a first-order language to represent a specific domain in terms of facts and rules. For our practical examples, each scheme (argument, attack, explanation) is represented as a rule in our implementation, along the lines explained in the Appendix.  
% In other words, a knowledge base, a set of argument and attack schemes should be provided as an input. 
The applicability of the proposed algorithms is demonstrated in Section~\ref{sec:running}. 

% This completes the major contribution of this paper. We have introduced a formal model of argument schemes and critical questions, shown how this can capture a Dungian $AF$, provided algorithms that compute acceptable sets of arguments, and proved  that these algorithms are sound and complete. We have also briefly described our implementation of these algorithms. We will return to an exploration of the formal model in the Appendix, where we study its relationship with \aspic, but next we look at its properties with respect to providing explanations.

\section{The Art of Explanations} \label{sec:explanation}
Through the formalism we offer, one can compute the set of acceptable arguments and/or attacks. The acceptable set of arguments and attacks represents the recommendations from the system, therefore it is crucial to understand the reasons behind these recommendations.
One major challenge is to communicate these results to non-technical people in a way they can understand and make informed decisions accordingly. 
Such an approach is crucial for working towards a seamless and inclusive integration of advanced, yet opaque, technologies. In this section, we focus on post-hoc \textit{explanation}s. Instead of trying to mechanistically interpret each procedural passage of a black-box system (e.g. how the activation of specific neurons within different layers of an artificial neural network affects the final result), we focus on the more human-readable argumentative explanations. Indeed, explanations are commonly understood as social acts that do not involve understanding how a thought comes to life through synaptic activation, but rather communicate the high-level rationale behind that thought. While there is no universal definition of what an explanation is \cite{vilone2021notions}, we discuss some of the desirable properties of an explanation along with different forms of explanation delivery tailored to users' needs, and we prove  that our approach shares these desirable properties. Explanations are key to making DSSs transparent, as they clarify the social and technological factors considered to make decisions. Since people also interact with DSSs, they may need further information to make informed decisions. %Such an approach would be important to overcome the ambiguity effect.

\subsection{Desirable Properties of Explanations}
%\nk{updated}
Many scholars have studied the general properties that effective explanations should fulfill. We single out the most intuitive of these features, as commonly used in the literature, and apply them to our proposed framework:
\begin{enumerate}
\item[$-$] [\textbf{Exhaustivity}] An effective explanation should cover every aspect of the explained procedure: what the AI system has done~(retrospective dimension in Responsible AI), what it is doing now and what it is going to do next~(prospective dimension of Responsible AI)~\cite{bellotti2001intelligibility}. Additional formulation of the exhaustivity principle can be found in more recent literature \cite{franklin2016high,blanchard2020explanatory} such as  the work of Kulseza \emph{et al.}~\cite{kulesza2013too} where exhaustivity is denoted as ‘completeness'.
 
\item[$-$] [\textbf{Selectivity}] An effective explanation should present only the causes that are relevant~(e.g. necessary and sufficient) to the explanatory purpose \cite{hesslow1988problem,hilton2017social,lipton1990contrastive,miller2017explainable,trabasso2003story}.
\item[$-$] [\textbf{Transferability}] An effective explanation should be able to transfer understanding from one party to another, where understanding is intended as ‘common knowledge' that is shared between those parties \cite{schank1986understanding,bex2016combining}. This may also involve the \emph{learning process} \cite{lombrozo2006structure,wilkenfeld2015inference}.
\item[$-$] [\textbf{Contextuality}] An effective explanation should account for the circumstances in which it occurs and the end-users to whom it is addressed. Intuitively, a context may be considered an assignment of values to variables \cite{diez2013general, gunning2019xai,hanson1965patterns,miller2019explanation, moore1993planning}.
\end{enumerate}

These desiderata are explicitly formalised by Castagna, McBurney, and Parsons in their Explanation–Question–Response dialogue protocol \cite{castagnaexplanation}, while recent dialogue-based and human-centered XAI literature further supports the need for interactive, user-adaptive, and context-aware explanation design \cite{mindlin2025beyond,rong2023towards,kim2024human,dhar2025beyond}.

\begin{myprop}
The formalism proposed in this paper fulfills the identified desirable properties of explanations: Exhaustivity, Selectivity, Transferability and Contextuality.
%The explanations implemented according to our formalism enjoy the properties of Exhaustivity, Selectivity, Transfer of Understanding and Contextuality.
\end{myprop}
\begin{proof}
\begin{itemize}
\item[]
\item[$(1)$] \emph{Exhaustivity} can be shown by referring to the operations of the {\sug} and {\expaf} algorithms. Every provided explanation is informed by the acceptable instantiation of the relevant argument (respectively, attack), thus embedding the rationale for its selection and clarifying what the system (i.e. a virtual agent executing {\sug} and {\expaf}) has done. What the system \textit{is currently doing} is delivering the output explanation, whereas \textit{what it is going to do next} will instead be to stop or to repeat (if requested) the previous steps after having consulted the underlying AF and the explainee's further inquiry.
\item[$(2)$] \emph{Selectivity} is rendered under our formalism and inherited by the explanations generated from {\expaf}. %Indeed, {\sug} focuses solely on pivotal arguments instead of computing all the acceptable ones given a knowledge base, as done in other argumentation theories such as {\aspic}. 
Consider an example where $SKB$ includes three facts $a$, $b$, $c$ and the defeasible rule $a,b,c \Rightarrow d$. In {\aspic}, there will be four arguments supporting $d$: $A_1:a$, $A_2:b$, $A_3:c$ and $A_4: A_1, A_2, A_3 \Rightarrow d$. In contrast, according to our representation, the defeasible rule becomes the argument scheme $\langle\{a, b, c\}, d, \{\}\rangle$, and there will be only one argument $\langle \{a,b,c\} , d\rangle$, which is the instantiation of that scheme. Note that this is the only argument that is directly relevant to any decision that hinges on $d$. Hence, an AF solely contains arguments and attacks that are relevant to a particular explanation. In other words, the number of $SKB$ arguments will never exceed, and is typically fewer than, the number of {\aspic} arguments.
\item[$(3)$] \emph{Transferability} implies sharing knowledge between the involved stakeholders. All the implicated algorithms account for acceptable scheme instantiations whose variables are substituted with elements of a common $SKB$ (Definition \ref{def:kb}). Thus, the delivery of the explanations conveys a sharing of knowledge between the concerned parties.  
\item[$(4)$] \emph{Contextuality} is embedded in Definition \ref{def:expli}. Indeed, the formal structure depicted in Definition \ref{def:expl} allows for adaptive explanations (via variables instantiation and natural language snippets selection, as will be shown later in the example in Section~\ref{sec:baulaexample}) that account for  
different circumstances, end-users' knowledge, and clarification needs.
\end{itemize}
\end{proof}

\subsection{Delivery of Explanations}
Another dimension to consider is how to deliver explanations to the end-users. The systematic review conducted by Islam \textit{et al.}~\cite{islam2022systematic} provides an outline of the four most frequent forms of explanations employed to clarify the decisions of different AI models.

\begin{description}
\item[Numeric] explanations are generated by statistically measuring the contribution of the input variables to the model's outcome. They demand high expertise to be understood, and they are useful for domain experts who would like to improve the performance of the developed models by understanding the impact of the input variables. 
\item[Rule-based] explanations illustrate a model’s decision-making process in the form of a tree or list. Such explanations are simpler than the numeric form and are mostly used in supporting recommendation systems developed for general users. One drawback of such techniques is that the generated tree or list can be too large to navigate easily unless efficient tree structures are used.
\item[Textual] explanations are mainly generated at the local scope, i.e. for an individual decision. These types of explanations are more expensive due to the higher computational power required by the underlying natural language processing methods. 
\item[Visual] explanations are generated using post-hoc visualisation techniques and encompass heat-maps, plots and charts. These are the most common types of explanations used in the literature.
\end{description}

%\nk{updated} 
Being particularly intuitive, textual and visual types of explanations may be considered the most user-friendly and easy to understand for non-technical people \cite{abdul2018trends,adadi2018peeking,le2020grace,vassiliades2021argumentation}. Our formalism provides explanations in both textual and visual formats. Definition \ref{def:expli} ensures the generation of natural language textual explanations. Figures~\ref{fig:impl-baula} and~\ref{fig:impl-baula-2} show an example of how the {\sug} algorithm can be harnessed to produce a visual representation of the argumentation framework that informed the involved decision. We demonstrate our formalism in action in Section~\ref{sec:running}, where textual and visual explanations are computed to explain the decision making process.

\section{Examples from Two Domains}
\label{sec:running}

%\nk{updated}
The framework described above could be applied to various domains. To illustrate this point, we provide two examples. First, we introduce a medical example where we demonstrate how our framework could be used to make a decision about what treatment to choose for a stroke survivor. Our second example is from the security domain and demonstrates how our framework could be deployed as part of a phishing tool to support end-users in their decision making about the safety of emails they have received. The second example is more complex in the sense that it uses subargument structures. Hence, we demonstrate how $\mathit{SubArg}$~(Definition~\ref{def:subarg}) could be used in practice to provide fine-grained contextual explanations\footnote{The visual explanations are generated automatically by our implementation; however, further human-computer interaction studies should be carried out to reach an optimal design that would be acceptable by users. In other words, there is no one best mode for all users. Different users will find different types and modes of explanations useful at different times. Ideally, a system should be able to adapt to users' needs as they change, in different circumstances and over time.}.

%The medical example \sdp{from Section\ref{sec:baula}} is also provided to demonstrate the applicability of the proposed algorithms. \sdpm{Phishing too?}

\subsection{A Medical Case of a Stroke Survivor} \label{sec:baula}

In this section, we look at a medical example where the decision maker, a general practitioner (GP) in this case, has to weigh up conflicting information from treatment guidelines in order to decide what treatment should be recommended to their patient, Baula. The example is adapted from our earlier work~\cite{ws-consult}. 

\begin{quote}
Baula is a 32-year-old person of African origin. Baula suffered a stroke and has hypertension. In order to prevent secondary stroke, Baula's blood pressure (BP) needs to be controlled. Baula has started using a new medication $c$ to control blood pressure as suggested by a GP. During a follow up visit, Baula's BP is 130/90 (indicating the treatment is having the desired BP lowering effect) but there is a side effect (swollen ankles). 
%In the light of this information, \textit{what} are the treatment options to consider and \textit{why}?
\end{quote}

\subsubsection{Domain and Knowledge Representation}
~\\
We chose a first-order language to represent the hypertension domain. This language consists of predicates of different arities. Variables are denoted by capital letters, the predicates are written in italics and the constants are in lower case. The corresponding scheme knowledge base includes information such as the clinical guidelines, patient information, and domain-specific schemes.

\textbf{Guideline representation.} %
In the domain and example that follow we refer to the NICE hypertension guidelines~\cite{NICE_guidelines}, a set of recommendations to help UK healthcare professionals diagnose and treat primary hypertension. The guidelines include treatment steps, such that a patient progresses to the next step and takes a new drug if their blood pressure control does not improve in the previous step. It provides guidance on which of the treatments or treatment combinations should be considered at each step. For example, $c$ (calcium-channel blocker~[ccb]) and $d$ (thiazide-like diuretic~[thiazide]) are two treatment options that may be offered if the patient facts indicate a goal of blood pressure reduction. A treatment that \prop{promotes} a \prop{goal} can be offered or not offered (predicates are \prop{action} and \prop{notaction} respectively). Moreover, a treatment can be marked as \prop{offered} at a specific time. A treatment can be \prop{indicatedAt} a specific step according to guidelines. \prop{greater} is used to define an ordering between different time points. A treatment that is previously prescribed \prop{may\_cause} a side effect.

\textbf{Patient information.} %
The choice of a treatment may depend on the \prop{fact}s about a patient. In the hypertension domain, \prop{age}, \prop{ethnic\_origin}, the current treatment \prop{step} in the treatment process and an \prop{observation} about the patient are important facts to consider before recommending a particular treatment. Observations include information such as whether any side effect has been reported or the desired goal (e.g. reduction in blood pressure) has been achieved. Such information can dynamically be added to the knowledge base. For example, in our previous work, we showed that the knowledge base can be populated with patient facts collected via wellness sensors~\cite{consult-medinfo}. Here, we assume that this information is known up front. 

\textbf{Argument schemes.} %
We use the ASPT scheme in order to construct arguments in support of different treatment options (Table~\ref{table:as}). There are different reasons precluding a treatment from being an option for a specific patient, so there are multiple critical questions associated with ASPT---we just show one in the following. The SE scheme ascertains that no treatment will be offered if a side effect is observed (i.e. $ASCQ($ASPT$)=\{$SE$\}$). By definition, SE is challenged by the SEF scheme in situations where the treatment is effective so should not be excluded as an option despite the side effect (i.e. $ASCQ($SE$)=\{\mathit{SEF}\}$). In Table~\ref{table:schemes}, we show these schemes represented by using the defined first-order language. Note that the notation follows Definition~\ref{def:as}. 

\begin{table*}[h]
\centering
\caption{Argument schemes used in the medical example}
\label{table:schemes}

\begin{tabular}{l l}
\toprule

%\textbf{Schemes} & \\ \hline

ASPT &  $\langle$ \{\prop{goal}(G), \prop{promotes}(TR,G), \prop{indicatedAt}(TR,S)\}, \prop{action}(TR), \{G,TR,S\} $\rangle$ \\ \midrule

SE& $\langle$ \{\prop{greater}(T,T'), \prop{offered}(TR,T'), \prop{may\_cause}(TR,SE)\}, \prop{notaction}(TR), \{T,T',TR,SE\} $\rangle$ \\ \midrule

SEF & $\langle$ \{\prop{greater}(T,T'), \prop{effective}(TR,T')\},  \prop{action}(TR), \{T,T',TR\} $\rangle$\\ \bottomrule 

\end{tabular}

\end{table*} 

\textbf{Attack schemes.} %
For this example, we need an attack scheme that is specific to the hypertension domain. This is the scheme ALT which defines an attack between two ASPT arguments when two treatments promoting the same goal are offered at a specific step. ALT has a similar intuition to the \textit{Argument from Alternative} scheme proposed by Walton~\cite{walton2008argumentation}. ALT is shown in Table~\ref{table:alt} in Section~\ref{sec:metamodel}.
The instantiation of this attack scheme will result in attacks among alternative treatment arguments in the argumentation framework. 

\subsubsection{Running the Medical Example}\label{sec:baulaexample}
~\\
%We will work through the case of Baula a 32-year-old person of African origin. Baula suffered a stroke and has hypertension. In order to prevent secondary stroke, Baula's blood pressure (BP) needs to be controlled. Baula has started using a new medication $c$ to control blood pressure as suggested by a GP. %We follow Baula through two GP visits. The objective is to decide on and monitor Baula's hypertension medication.
%\input{motivating-example}

%\nk{se issue fixed.}

The building blocks to represent the medical example have been introduced. We now illustrate the use of the {\sug} algorithm on the example. 
The two inputs provided to the algorithm are $ASPT$ and $\mathit{preferred}$, respectively. In our running example, the goal is set to reducing blood pressure ($rbp$) by default.
The construction of the arguments will start by initializing $ASPT$ according to the information available in the scheme knowledge base. The use of the $\mathit{preferred}$ semantics allows for multiple acceptable sets of arguments and attacks. The human user (e.g. Baula's GP) will make a final decision in the light of the suggested possible solutions. Table~\ref{table:args} shows all the arguments generated by the algorithm. The arguments are computed as a result of the instantiation of the relevant argument schemes defined in Table~\ref{table:schemes}, and the notation follows Definition~\ref{def:arg}.

\begin{table*}[htb]
\centering
\caption{Arguments used in the medical example}
\label{table:args}

\begin{tabular}{l l}
\toprule

$[ASPT]arg_1$: & $\langle$ \{\prop{goal}(rbp), \prop{promotes}($c$,rbp), \prop{indicatedAt}($c$,s1)\}, \prop{action}($c$) $\rangle$ \\ \midrule

$[ASPT]arg_2$: & $\langle$ \{\prop{goal}(rbp), \prop{promotes}($d$,rbp), \prop{indicatedAt}($d$,s1)\}, \prop{action}($d$) $\rangle$ \\ \midrule

$[SE]arg_{1.1}$: & $\langle$ \{\prop{greater}($t_2$,$t_1$), \prop{offered}($c$,$t_1$), \prop{may\_cause}($c$,swollen-ankles)\}, \prop{notaction}($c$) $\rangle$ \\ \midrule

$[SEF]arg_{1.1.1}$: & $\langle$ \{\prop{greater}($t_2$,$t_1$), \prop{effective}($c$,$t_1$)\},  \prop{action}($c$) $\rangle$\\ \bottomrule

\end{tabular}
\end{table*} 

\begin{figure*}[h]
\centering
\includegraphics[scale=0.85]{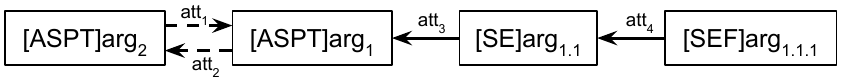}
\caption{{\sug} algorithm constructs this AF for the medical example. The arguments are the instantiations of three schemes: ASPT, SE and SEF~(Table~\ref{table:schemes}). ${att}_1$ and ${att}_2$ are the instantiations of the domain-specific attack scheme, ALT. ${att}_3$ and ${att}_4$ are generated as instances of the attack scheme $T_{cq}$~(Table~\ref{table:att_schemes}). Dashed arrows represent domain-specific attacks, solid arrows represent attacks arising from the use of critical questions.}
\label{fig:combined}
\end{figure*}

The arguments $arg_1$ and $arg_2$ are constructed as a result of the instantiation of ASPT. The CQs for each scheme are considered in the following steps.
SE is relevant only to $arg_1$; given the side effects, there is an attack generated on $arg_1$ from $arg_{1.1}$. Although Baula reports side effects, $c$ is still effective at reducing blood pressure~($rbp$). Therefore, $arg_{1.1.1}$ attacks $arg_{1.1}$ as well. 
Figure~\ref{fig:combined} depicts the resulting argumentation framework, where arguments are displayed as boxes, the solid arrows represent attacks instantiated by $T_{cq}$, and the dashed arrows show attacks instantiated by the ALT scheme, annotated with a unique label $att_i$. For simplicity, the names of the attack schemes are not used to label the arrows. Since each attack is instantiated based on an attack scheme, there is an internal structure that could represent an attack semantically. For example, $att_{4}$, which conforms to the attack scheme $T_{cq}$, is instantiated as: $\langle$ \{$[SEF]arg_{1.1.1}$, $[SE]arg_{1.1}$, \prop{challenges}($\mathit{SEF}$, $SE$)\}, \prop{attacks}($arg_{1.1.1}$, $arg_{1.1}$) $\rangle$. $att_3$ is instantiated in a similar manner. $att_{1}$ is an instance of the domain-specific attack scheme ALT, and it is instantiated as: $\langle$ \{$[ASPT]arg_2$, $[ASPT]arg_1$, \prop{alt}($c$, $d$), \prop{indicatedAt}($c$, $s1$), \prop{indicatedAt}($d$, $s1$)\}, \prop{attacks}($arg_2$, $arg_1$) $\rangle$. $att_2$ is instantiated similarly. 

The {\sug} algorithm returns the set of acceptable arguments and attacks~(Corollary~\ref{corol:acc}). Under the preferred semantics, there are two extensions: (\{$arg_1$, $arg_{1.1.1}$\}, \{$att_2$, $att_{4}$\}) and (\{$arg_2$, $arg_{1.1.1}$\}, \{$att_1$, $att_{4}$\}). An extension could be explained to a user in various ways as discussed in Section~\ref{sec:explanation}. In the following, we introduce some possible explanations that could be offered to Baula's GP.

\textbf{Explaining the Possible Solutions.}
As argument and attack schemes are associated with explanation schemes, agents can instantiate them with an algorithm like {\expaf} to generate explanations in natural language (Definition~\ref{def:expli}). In Section~\ref{sec:metamodel}, we introduced $\texttt{es}^{aspt}$ as an explanation scheme for ASPT. In a similar way, we can describe an explanation scheme for the ALT scheme as: $\langle $ \textit{``Since A.TR and B.TR promote the same goal at step S, A.TR is an alternative to B.TR; hence, they should not be offered together.''}, $\{A.TR,B.TR,S\}$$\rangle$. 

When we consider the following extension (\{$arg_2$, $arg_{1.1.1}$\}, \{$att_1$, $att_{4}$\}), {\expaf} will generate an explanation for each acceptable argument and attack. For example, an explanation for $arg_2$ will be \textit{``Treatment $d$ should be considered at step 1 as it promotes the goal of reducing blood pressure.''}; and an explanation for $att_1$ will be \textit{``Since $d$ and $c$ promote the same goal at step 1, $d$ is an alternative to $c$; hence, they should not be offered together.''}, applying the explanation scheme described above. The remaining explanations are generated in a similar way. $arg_{1.1.1}$ can be explained as \textit{``Treatment $ccb$ can be considered as it was an effective treatment at time $t1$.''}; and $att_4$ can be explained as \textit{``The scheme $\mathit{SEF}$ is a critical question of the scheme $se$''}.
Collating and merging each individual explanation will result in a more complete and informative snippet of text, such as: 

\begin{quote}
    \textit{Thiazide-like diuretics and calcium-channel blockers promote the same goal at step 1 since a thiazide-like diuretic is an alternative to a calcium-channel blocker; hence, they should not be offered together. A calcium-channel blockers treatment could be considered as it was an effective treatment at time t1, but it may cause side effects. Otherwise, a thiazide-like diuretic treatment should be considered at step 1 as it promotes the goal of reducing blood pressure.} 
\end{quote}

Notice how this explanation is tailored to the specific clinical conditions of the patient, making it highly relevant to the end-user (Contextuality). It also leverages a shared set of knowledge, such as the involved treatments and the side effects (Transferability), by instantiating acceptable schemes and clarifying why others have been excluded whilst avoiding superfluous information (Selectivity). Finally, while delivering the explanation (current state), the system underscores the rationale behind the algorithms' recommendation (past state), preparing (future state) for stopping or further clarification requests (Exhaustivity).

\begin{figure*}[h]
\centering
\includegraphics[scale=0.6]{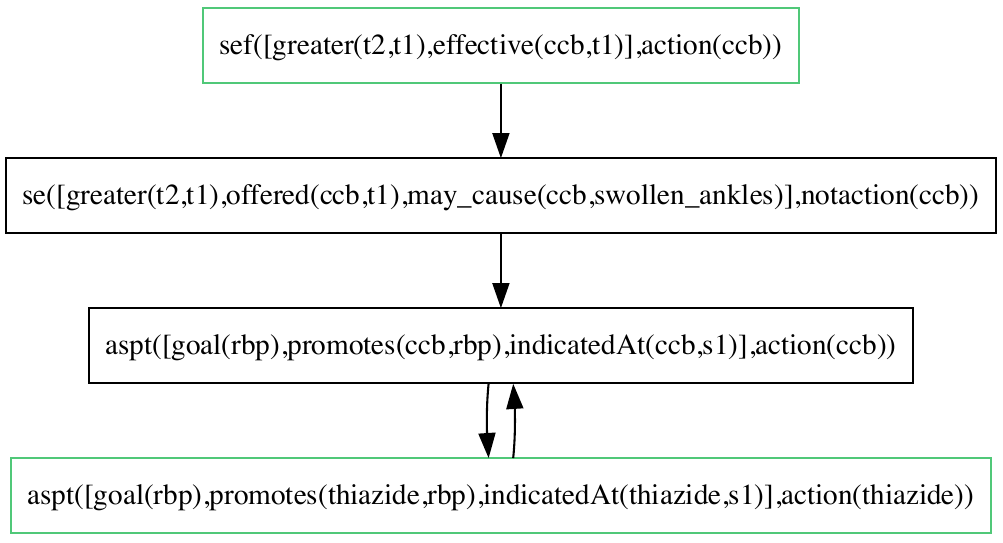}  
\caption{One extension recommends offering a new treatment thiazide ($d$).}
\label{fig:impl-baula}
\end{figure*}

\vspace{0.2cm}
\textbf{What treatment to offer and why?}
Given the suggested treatments and explanations, one option is to continue the current treatment $c$ as it is effective, another option is to offer a new treatment such as $d$. Baula's GP should also consider Baula's preferences when making a decision. 

\begin{figure*}[htb]
\centering
\includegraphics[scale=0.6]{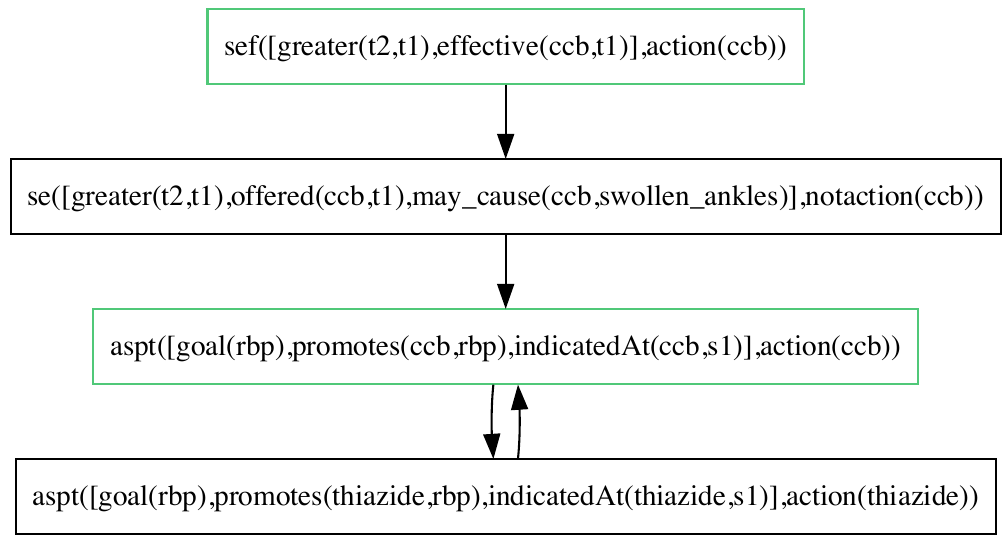}  
\caption{Second extension recommends using the current treatment ccb ($c$).}
\label{fig:impl-baula-2}
\end{figure*}

We can also use our tool in order to compute acceptable arguments and attacks. As mentioned earlier, our tool is capable of generating textual and visual explanations for different extensions. 
%Figures~\ref{fig:impl-baula}~and~\ref{fig:impl-baula-2} are generated by using our tool. 
%We provide an example implementation of the proposed approach in our GitLab repository\footnote{\url{https://git.ecdf.ed.ac.uk/nkokciya/explainable-argumentation/}}. Baula's example is also provided to demonstrate the applicability of the proposed algorithms. By running the code, one can get the textual explanations for acceptable arguments and attacks as described in this paper. In our implementation, we make use of \textit{Aspartix}, an answer set programming approach to find the justified arguments of an argumentation framework~\cite{egly2008aspartix}. In a first-order language, we describe the knowledge base, the argument and attack schemes, and data about Baula in terms of facts and rules. More use cases can be described in a similar manner. We also make our Python-based implementation public; we share an implementation of the proposed algorithms that use explanation templates to generate textual explanations. Moreover, our implementation provides means to export the generated Dung AF as a graph, which is useful in providing a visual explanation of the constructed arguments and attacks. 
Figure~\ref{fig:impl-baula} depicts one extension as a Dung AF where the recommended action is offering a new treatment $d$ (thiazide). Each box represents an argument constructed using argument schemes, and each arrow represents an attack between arguments constructed using attack schemes. The acceptable arguments are highlighted with a green color. Note that since we are using preferred semantics in this example, there is also another extension (i.e. another graph) supporting the idea of using the current treatment $c$ (ccb), as depicted in Figure~\ref{fig:impl-baula-2}.

\subsection{Catch the Phish: A Security Case}
\label{sec:phishing}
%\nk{NK: New section added}
%\nkm{Nadin will read after this}

We now focus on a new example from the security domain, namely the \textit{phishing} domain. This is a particularly difficult domain to work with, since users come from diverse backgrounds and have different understandings of the emails they are interacting with. It becomes crucial to assist users in spotting phishing emails as quickly as possible so that they do not reveal their sensitive information to malicious attackers. 

Analysing emails automatically is a challenging task since attackers are adept at evading even sophisticated AI filters in order to reach end users and harm them by gaining access to their sensitive information. To prevent this, most organisations also rely on phishing reporting systems, where end-users could report suspicious activity to protect themselves and also their organisations. The phishing ecosystem in an organisation can therefore be seen as a DSS that consists of people and AI components. Some reported emails could be more dangerous than others, and such emails need the immediate attention of IT teams who could take appropriate measures such as removing emails from mail boxes or updating firewall rules. 

An email sent to a user has many components such as email headers and the email body. There are many features (e.g. the scam type, the sender, DKIM signature and so on) to consider before deciding if a particular email is phishing or not. We now consider a simplified example that is adapted from Althobaiti~\emph{et al.}~\cite{althobaiti2021chi}. 

\begin{quote}
A user receives an email that includes the following URL:  {\small{https://www.bestch\'ange.ru/exchangers/mkt=en\&id=234}} but they are unsure about the safety of the URL of the website. The user needs guidance to decide on the safety of the email. 
\end{quote}

Our focus is on analysing URLs to spot phishing if possible. A phishing tool that is based on our framework analyses URLs to provide explanations to the user to help them decide what to do about the received email. For this, a phishing report could be shown to the end-user to clarify the reasoning steps that determine why a certain email could be phishing~\cite{pilavakis2023didn}; or IT teams could benefit from such a tool to decide if an email is phishing~\cite{saka2022context}. We will now demonstrate how our framework could be used in order to assist the end-user in their decision-making. 

\subsubsection{Argument Schemes for Phishing}
~\\
Argumentation and attack schemes to represent the running example (Tables~\ref{tab:factual},~\ref{tab:manipulation} and~\ref{tab:attacks}) are based on the phishing features provided in the work of Althobaiti et al.~\cite{althobaiti2021chi}. Table~\ref{tab:factual} shows the argument schemes Red Alert~(RA) and Phish Alert~(PA). Both schemes are based on the factual URL features such as the domain information of the URL contained within an email. In RA, one feature to consider is the domain age of a URL; most phishing emails include domains that are newly created. $RA.p_2$ captures this by checking whether the domain was created within the last three months. Another feature to consider is to use a search engine such as Google to search for the domain in question~($RA.p_3$). If the domain does not appear in the top search results, this is an indication that the domain could be malicious (or new). RA will raise a red flag if both features are observed. PA will then mark an email as phishing if a red flag is raised for an email.  

\begin{table*} [htb]
\caption{Factual URL features to measure trustworthiness of a domain}
\label{tab:factual}

\begin{subtable}[c]{0.5\textwidth}
\subcaption{Factual information about the domain itself} \label{tab:redflag}
\small
\centering
\begin{tabular}{l}
\toprule
\textbf{Red Alert (RA)}= $\langle \{p_1,p_2,p_3\}, c, \{\texttt{U}, \texttt{E}\} \rangle$\\
\midrule
%\\

\textit{$p_1$:} \texttt{U} is a \textit{URL} in the email \texttt{E}\\
\textit{$p_2$:} The domain age of \texttt{U} is less than 3 months\\
\textit{$p_3$:} No match for \texttt{U} in top search results\\
\par\noindent\rule{6cm}{0.4pt}\\
\textit{ $c$:} Red flag `r' should be raised for \texttt{E}\\
\bottomrule
\end{tabular}

\end{subtable}%
\begin{subtable}[c]{0.5\textwidth}
\subcaption{Red flags are a strong indication for phish} \label{tab:phish}
\small
\centering
\begin{tabular}{l}
\toprule
\textbf{Phish Alert (PA)}= $\langle \{p_1\}, c, \{\texttt{E}\} \rangle$\\
\midrule
%\\
\textit{$p_1$:} Red flag `r' is raised for the email E\\
\\
\\
\par\noindent\rule{5cm}{0.4pt}\\
\textit{ $c$:} \texttt{E} should be marked as `phish'\\
\bottomrule
\end{tabular}

\end{subtable}
\end{table*}

In Table~\ref{tab:manipulation}, we introduce Yellow Alert~(YA) and Mixed Languages~(ML) argument schemes to describe the manipulation tricks that could be important to identify phish. In YA, the number of subdomains is checked to see if it is less than four ($YA.p_2$). The phishing literature suggests that a low number of subdomains could be an indication of phishing. Attackers also try to imitate top targeted domains to trick  users, $YA.p_3$ checks this. If both features hold, then a yellow flag will be raised for the particular email. The ML scheme checks if a particular URL includes characters from different alphabets. This is also a known manipulation trick for URLs. In such cases, the email is explicitly marked as using mixed alphabets within the URL.

\begin{table*} [htb]
\caption{Manipulation Tricks for URLs} 
\label{tab:manipulation}

\begin{subtable}[h] {0.5\textwidth}
\subcaption{Domain features are important to spot phish} \label{tab:yellowflag}
\centering
\small
\begin{tabular}{l}
\toprule
\textbf{Yellow Alert (YA)=}\\ $\langle \{p_1,p_2,p_3\}, c, \{\texttt{U}, \texttt{E}, \texttt{S}, \texttt{D}\} \rangle$\\
\midrule
%\\
\textit{$p_1$:} \texttt{U} is a \textit{URL} in the email \texttt{E}\\
\textit{$p_2$:} The number of subdomains \texttt{S} is $<4$\\
\textit{$p_3$:} \texttt{U} is similar to a top targeted domain \texttt{D}\\
\par\noindent\rule{6cm}{0.4pt}\\
\textit{ $c$:} Yellow flag `y' should be raised for \texttt{E}\\
\bottomrule
\end{tabular}

\end{subtable}%
\begin{subtable}[h] {0.5\textwidth}
\subcaption{Mixed use of alphabets for a URL in an email} \label{tab:mixedlang}
\centering
\small 
\begin{tabular}{l}
\toprule
\textbf{Mixed Lang (ML)}=$\langle \{p_1,p_2\}, c, \{\texttt{U}, \texttt{E}\} \rangle$\\
\\
\midrule
%\\
\textit{$p_1$:} \texttt{U} is a \textit{URL} in the email \texttt{E}\\
\textit{$p_2$:} \texttt{U} uses different alphabets\\
\\
\par\noindent\rule{6cm}{0.4pt}\\
\textit{ $c$:} Mixed language use for \texttt{E} should be `True'\\
\bottomrule
\end{tabular}

\end{subtable}

\end{table*}

\subsubsection{Attack Schemes for Phishing} 
~\\
In Table~\ref{tab:attacks}, we introduce a variation of the ALT attack scheme that is called \textit{FALT}. A symmetrical attack is defined between two arguments of different types. Hence, we need two schemes to define such attacks explicitly. Note that this will be an important feature when we try to explain the decisions later on. In ${FALT}_1$, we define an attack from an argument of type YA to an argument of type RA. ${FALT}_2$ is defined similarly to encode the attack in the opposite direction. This encodes the domain knowledge that an email should not have red and yellow flags at the same time. We will again consider the undercutting attack defined in Table~{\ref{table:t1}}. In this particular example, we define that an ML argument will challenge a YA argument, i.e. $ASCQ(YA)=\{ML\}$. 

\begin{table*} 
\caption{A Symmetrical Attack between Arguments with different types} 
\label{tab:attacks}

\begin{subtable}[h] {0.5\textwidth}
\centering
    \subcaption{Attack from \textit{YA} to \textit{RA}}\label{table:attflags}
    % \begin{tabular}{l} 
    %     \toprule
    %     \textbf{FALT}$_1$=$\langle \{p_1$-$p_4\}, c, \{\texttt{B}, \texttt{A}, \texttt{B.E}, \texttt{A.E}\} \rangle$\\ \midrule
    %     %\\
    %     \textit{$p_1$:} \texttt{B} is an argument of $YA$ \\
    %     \textit{$p_2$:} \texttt{A} is an argument of $RA$ \\
    %     \textit{$p_3$:} \texttt{B.E} has a yellow flag `y' \\
    %     \textit{$p_4$:} \texttt{A.E} has a red flag `r' \\
    %     \par\noindent\rule{5cm}{0.4pt}\\
    %     \textit{ $c$:} $p_1$ attacks $p_2$\\ 
    %     \bottomrule
    %   \end{tabular}
    \begin{tabular}{l} 
        \toprule
        \textbf{FALT}$_1$=$\langle$ (`$ya$', `$ra$'), $\{p_1$-$p_4\}, c, \{\} \rangle$\\ \midrule
        %\\
        \textit{$p_1$:} $[ya]arg \in \mathcal{A}_{SKB} $ \\
        \textit{$p_2$:} $[ra]arg \in \mathcal{A}_{SKB} $ \\
        \textit{$p_3$:} $[ya]arg.E$ has a yellow flag `y' \\
        \textit{$p_4$:} $[ra]arg.E$ has a red flag `r' \\
        \par\noindent\rule{5cm}{0.4pt}\\
        \textit{ $c$:} $[ya]arg$ attacks $[ra]arg$\\ 
        \bottomrule
      \end{tabular}
  \end{subtable}%
  \begin{subtable}[h] {0.5\textwidth}
\centering
      \subcaption{Attack from \textit{RA} to \textit{YA}}\label{table:attflags2}
    \begin{tabular}{l} 
        \toprule
        \textbf{FALT}$_2$=$\langle$ (`$ra$', `$ya$'), $\{p_1$-$p_4\}, c, \{\} \rangle$\\ \midrule
        %\\
        \textit{$p_1$:} $[ra]arg \in \mathcal{A}_{SKB} $ \\
        \textit{$p_2$:} $[ya]arg \in \mathcal{A}_{SKB} $ \\
        \textit{$p_3$:} $[ra]arg.E$ has a red flag `r' \\
        \textit{$p_4$:} $[ya]arg.E$ has a yellow flag `y' \\
        \par\noindent\rule{5cm}{0.4pt}\\
        \textit{ $c$:} $[ra]arg$ attacks $[ya]arg$\\ 
        \bottomrule
      \end{tabular} 
  \end{subtable}

\end{table*}

\subsubsection{Phishing Example as an Argumentation Framework}
\begin{figure}[h]
\centering
    \includegraphics[scale=0.8]{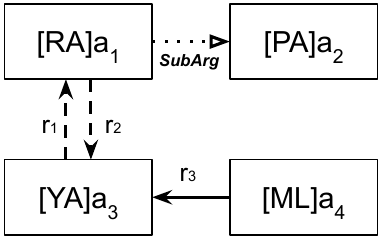}
    \caption{In this argumentation framework, the arguments are instantiated based on four argument schemes: RA, PA, YA and ML~(Tables~\ref{tab:factual} and~\ref{tab:manipulation}). $r_1$ and $r_2$ are the instantiations of domain-specific attacks $FALT_1$ and $FALT_2$~(Table~\ref{tab:attacks}). $r_3$ is the instantiation of $T_{cq}$~(Table~\ref{table:att_schemes}), and $SubArg$ relation defines a subsuming relation between [RA]$a_1$ and [PA]$a_2$~(Definition~\ref{def:subarg}). Dashed arrows represent domain-specific attacks, solid arrows represent attacks arising from the use of critical questions.}
    \label{fig:phish-all}
\end{figure}

~\\
In the running example, four arguments will be computed according to our framework as depicted in Figure~\ref{fig:phish-all}. The phishing tool will generate [RA]$a_1$, since the domain is newly created and the tool could not find the domain (\texttt{bestch\'ange.ru}) as a top result in the search engine. Since a red flag is raised, [PA]$a_2$ is generated as well. This argument marks the email as phish. The phishing tool finds out that the number of subdomains is less than 4, and also it identifies that the URL is similar to a top targeted domain (\texttt{bestchange.ru}). Hence, [YA]$a_3$ is generated to raise a yellow flag. The phishing tool also analyses the URL to detect the use of mixed language (e.g. the presence of \texttt{\'a}) within the URL. This is encoded in a new argument, [ML]$a_4$. 

%\nk{updated}
The phishing tool also generates three attacks ($r_1$--$r_3$) and one subsuming relation. $r_1$ and $r_2$ are instantiations of two attack schemes $FALT_1$ and $FALT_2$, respectively. $r_3$ is the instantiation of $T_{cq}$~(i.e. ML is the critical question of YA), and the $SubArg$ relation depicts the subargument relation as captured in Definition~\ref{def:subarg}~(i.e. $a_1$ is the subargument of $a_2$). Hence we can see that our framework can capture different types of attacks by the use of attack schemes. We showed three such attacks in our running example. This argumentation framework can then be used to compute acceptable arguments and attacks. The explanation schemes will be used to generate the explanations accordingly.

\subsubsection{Phishing Example with Explanations}
~\\
We now use \textit{preferred semantics} to compute the extensions. There is one extension in our running example. Similar to the previous example, the {\sug} algorithm will return the set of acceptable arguments and attacks. In Table~\ref{table:expTemplates}, we provide a set of explanation schemes for the argumentation and attack schemes. These schemes could be used to provide a justification for an acceptable argument/attack by using {\expaf} algorithm. Unlike in the previous example, we now show how the explanation schemes could be applied to explain why a particular argument is accepted or defeated. We also demonstrate the application of $\mathit{SubArg}$ function to generate a narrative summary given an argumentation framework.

\begin{table*}[h]
\centering
\caption{Texts from the Explanation schemes for the Phishing Example}
\label{table:expTemplates}
%\begin{tabular}{|l|l l|} 

\begin{tabular}{p{1cm} p{10cm}}
\toprule

RA &  \textit{``The reported email has a red flag, because the domain for \{U\} was created very recently, and we could not find a match for it in the search engine.''}\\ \midrule

PA & \textit{``The reported email \{E\} is marked as phish.''} \\ \midrule

YA & \textit{``The reported email includes the URL \{U\}, and we issued a yellow flag for this domain. \{U\} has \{S\} subdomains, which is lower than 4. \{U\} is also similar to a targeted domain \{D\}, it is likely that the attackers want to make you believe that this is a genuine website. Hence, a yellow flag has been raised for the reported email \{E\}.''} \\ \midrule 

ML &  \textit{``We detected a mixed language use for the reported email \{E\}.''}\\ \midrule 

T$_{cq}$ & \textit{``An argument of type \{X\} challenges an argument of type \{Y\}. Hence, \{X\} is invalidating the presence of \{Y\}.''} \\ \midrule 

FALT$_{1}$ & \textit{``A yellow flag argument \{B\} is attacking a red flag argument \{A\}.''} \\ \midrule 

FALT$_{2}$ & \textit{``A red flag argument \{A\} is attacking a yellow flag argument \{B\}.''}\\ \bottomrule 

\end{tabular}
\end{table*} 
\vspace{0.15cm}
\paragraph{Explanations based on winning (sub)arguments.} 
{\expaf} returns explanations for the accepted arguments and attacks. A possible implementation could only focus on the use of accepted arguments~(i.e. $E_{arg}$). One can also decide that an argument explanation should be followed by its subargument explanation(s)---if there are any---to make a coherent explanation.

\begin{figure}[htb]
\centering
    \includegraphics[scale=0.8]{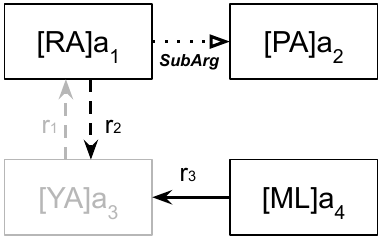}
    \caption{The argumentation graph for the Phishing example.}
    \label{fig:phish-v1}
\end{figure}

The extension (\{$a_1$, $a_2$, $a_4$\}, \{$r_2$, $r_3$\}) is depicted in Figure~\ref{fig:phish-v1}. An example explanation then can be represented as follows: \textit{``The reported email has a red flag, because the domain for {\small{https://www.bestch\'ange.ru/exchangers/mkt=en\&id=234}} was created very recently, and we could not find a match for it in the search engine. The reported email \texttt{\#1912} is marked as phish. We detected a mixed language use for the reported email \texttt{\#1912}.''} Note that in this example there is a subsuming relation between $a_1$ and $a_2$ since the argument for a Phish Alert depends on the argument for a red flag. Such relations are useful to know to generate an explanation that has a contextual narrative. It is more useful to get an explanation for the specific argument --- that the red flag was raised because of the age of the URL --- than for the less specific argument --- that the alert is because a red flag has been raised. 
% The explanation would be the same for the second extension~(\{$a_1$, $a_2$, $a_4$\}, \{$r_3$\}) depicted in Figure~\ref{fig:phish-v2}, since the winning set of arguments is the same.

%\begin{figure}[htb]
%\centering
%    \includegraphics[scale=0.9]{figures/EUMAS-extension-v2.pdf}
%    \caption{Extension 2: The argumentation graph for the Phishing example.}
%    \label{fig:phish-v2}
%\end{figure}

\paragraph{Explanations based on winning arguments and attacks.} If one wants to learn more about why $a_3$ is defeated, then the explanation schemes provided for $r_2$ and $r_3$ could also be incorporated to justify this. For this, the explanations could be based on winning attacks and arguments~(i.e. $E_{arg}$ and $E_{att}$). For Figure~\ref{fig:phish-v1}, an explanation could be: \textit{``We detected a mixed language use for the reported email \texttt{\#1912}. An argument of type \texttt{ML} challenges an argument of type \texttt{YA}. Hence, \texttt{ML} is invalidating the presence of \texttt{YA}. A red flag argument $a_1$ is attacking a yellow flag argument $a_3$.''} One may explore even more details about this explanation, such as asking for more information about $a_1$. 
%For Figure~\ref{fig:phish-v2}, an explanation could be: \textit{``We detected a mixed language use for the reported email \texttt{\#1912}. An argument of type \texttt{ML} challenges an argument of type \texttt{YA}. Hence, \texttt{ML} is invalidating the presence of \texttt{YA}.''}

%\sdpm{What do we want the reader to take away from the examples. What have they illlustrated?}

\subsection{Discussion of the Examples}

In this section, we provided two examples to show how the proposed algorithms work by using the new formalism {and the implementation} introduced in Section~\ref{sec:metamodel}. {\sug} is a powerful algorithm that returns an argumentation framework where arguments and attacks have clear internal structures. Given an argumentation framework represented in our formalism, one can use it to implement various user interfaces in DSSs to assist users. In the medical example, health practitioners can benefit from it to choose an appropriate treatment. In the phishing example, a user could get a brief explanation to understand why a particular email is classified as phish. Or IT teams could use a more detailed explanation to define their mitigation strategies and revisit their current set of schemes. 

{\expaf} is a generic algorithm that returns all explanations for winning arguments and attacks. Here, we showed that {\expaf} could be customised to return explanations at various levels of granularity or sophistication. As future work, it is important to present explanations coming from argument and attack schemes in a user-friendly manner, possibly by developing interactive tools. Large language models~(LLMs) could be used to generate coherent explanations given an argumentation framework. However, user studies should be conducted to understand what users need, and new tools should be developed based on the findings. 

\section{Related Work}\label{sec:rw}
%\nkm{Isabel to update this section with new papers now that the structure is kinda set?}

 There are applications of argumentation in various domains such as medicine~\cite{Fox:07,Glasspool:07,ws-consult}, multi-agent systems~\cite{atkinson2007practical,argtrust16,toit-17-priarg} and legal reasoning~\cite{prakken2013formalization,gordon2009legal, prajescu2025argumentation}. We are specifically interested in works that make use of argument schemes, since we care about the internal structure of arguments and attacks to increase explainability in various domains. Such an approach would better assist humans in making informed decisions. 

Argument schemes can be seen as reasoning patterns to represent arguments in a systematic way~\cite{walton2008argumentation,walton2015classification,wagemans2016constructing}. Argument schemes and their associated critical questions are often modelled as defeasible inference rules. Prakken~\textit{et al.} model legal cases as argument schemes together with their associated undercutting attacks within the ASPIC+ framework~\cite{prakken2013formalization}.
Similar to us, they model CQs as argument schemes that can be challenged by other CQs.
Atkinson~\textit{et al.} propose an argumentation-based approach to reason with defeasible arguments~\cite{atkinson2006argumentation}. Unlike us, Atkinson~\textit{et al.} do not provide a formal representation for the CQs, but they use CQs to manually construct arguments in natural language. 
Atkinson and Bench-Capon use Action-based Alternating Transition Systems to represent argument schemes and their CQs in a multi-agent setting~\cite{atkinson2007practical}.
They represent values as part of argument schemes, and an agent's action results in demotion or promotion of a value. We focus more on constructing structured AFs automatically and translating acceptable arguments/attacks to explanations into natural language. Reasoning about argument schemes while considering preferences, such as ethical values, is part of our future work. 

%In our work, we provide a high-level description of the argumentation components, and articulate an algorithm to construct arguments and attacks automatically. 

%\nk{placeholder for ~\cite{gordon2009legal}} 

An overview of the uses of argumentation for explainable AI in the context of clinical decision support is provided by Caroprese, Vocaturo and Zumpano~\cite{caroprese2022argumentation}. Various argumentation-based approaches focus on the medical domain and determining treatment options. Tolchinsky~\textit{et al.} propose an agent-based architecture, Carrel+, to help transplant physicians in deliberating over organ viability~\cite{tolchinsky2006increasing}.
Gordon and Walton generalise Dung's abstract argumentation frameworks~\cite{Dung95} such that the arguments have weights to help one choose among alternative options~\cite{gordon2016formalizing}. Similar to us, they provide a formal model of a structured argument. However, in addition, we model different types of attacks through attack schemes and use explanation schemes to clarify the decisions that agents make in a specified domain. In contrast, we use the labelling semantics for abstract AFs and compute a set of acceptable arguments together with their justifications rather than labelling the (un)supported statements. In this paper, our focus is not on weighing arguments, argument accrual or deliberation dialogues. 

Additional approaches incorporate time elements into the argumentation. Glasspool \textit{et al.}~\cite{glasspool2006argumentation} construct and evaluate pro and con arguments on different treatment options. Consequences over time are mapped by constraining some types of arguments related to particular actions or events to occur or not occur before, after or simultaneously with others. Each argument is evaluated independently. Our approach supports reasoning over the knowledge available at a given point in time within a single AF. ArguEIRA~\cite{grando2013argumentation} is an ASPIC-based clinical decision support system aimed at detecting a patient's anomalous reaction to a medication. ArguEIRA relies on a KB of clinical information on expected reactions to medication and argument schemes to generate an AF. Similarly to our approach, the authors have a separation between the KB and the AS; however, the notion of time as implemented in ArguEIRA is in order to enable the system to differentiate between immediate and eventual responses to treatment. 
%In our work, we use the notion of time to support decision at different times in the patient's treatment of a chronic condition. 
The authors stress the importance of feedback to the clinician in order for the system to be used and trusted. This is a relevant consideration that we want to investigate further. 

Some work combines argumentation with explanations. Kakas, Moraitis and Spanoudakis propose an approach to take scenario-based preferences in a tabular format and translate these preferences into a \textit{Gorgias} argumentation theory and code automatically~\cite{kakas2019gorgias}.
%Argumentation, specifically the ability to incorporate the rationale for arguments and attacks, provides a structure upon which explanations can be constructed. 
Rago, Cocarascu and Toni propose an application of Tripolar argumentation frameworks~(TFs) to support argumentation based explanations in recommender systems~\cite{rago2018argumentation}. The method relies on visual representations of the argumentation frameworks, which includes supporting and attacking arguments, and allows users to tweak the recommendations. Unlike our work, neither of these approaches provides a natural language explanation. In addition, we believe that whilst arguments can encapsulate premises and claims, even in the case where these are instantiated through the use of argument schemes, simply putting forward extensions or collections of arguments falls short of constituting an explanation \cite{miller2019explanation}. 
A more recent account of argumentative explanations for recommender systems involving TFs has been outlined in the work of Rago \textit{et al.}~\cite{rago2021argumentative}. Additionally, Fazzinga \textit{et al.}~\cite{fazzinga2021argumentative} introduce a conversational agent that formulates on-demand explanations computing an underlying Bipolar AF; however, the approach does not incorporate attack schemes. Zeng \textit{et al.}~\cite{zeng2020explainable} introduce a formalism to employ Qualitative Preference Decision Frameworks to generate dialogical explanations based on focused and selected information within the reasoning process focusing on preferences. Furthermore, this approach does not use argument schemes (unlike our approach).  Groza \textit{et al.}~\cite{groza2021agents} describe a diagnostic system that leverages argumentative explanations informed by machine learning algorithms to ensure transparency and eschew black-box-based outcomes; their argument evaluation relies on multi-agent voting and certainty-weighted decision metrics rather than formal argumentation framework semantics.
% Additionally, Galassi and Torroni~\cite{fazzinga2021argumentative} introduce a conversational agent that formulates on-demand explanations computing an underlying Bipolar AF. Zeng \textit{et al.}~\cite{zeng2020explainable} introduce a formalism to employ Qualitative Preference Decision Frameworks to generate dialogical explanations based on focused and selected information within the reasoning process.  Groza \textit{et al.}~\cite{groza2021agents} describe a diagnostic system that leverages argumentative explanations informed by machine learning algorithms to ensure transparency and eschew black-box-based outcomes.

A different approach that is focused on explainable AI in the context of classification problems is proposed by Longo \textit{et al.}~\cite{longo2025computational}. This framework integrates a Logic Learning Machine for rule extraction with structured argumentation to resolve conflicts in multi-class classification. They treat ``if-then'' rules as defeasible arguments, and instantiate an argumentation framework where conflicts are handled as rebuttal attacks. The explanation for a classification decision is constituted from the arguments in the extensions (grounded, preferred). This approach does not make use of argumentation schemes.

A few papers illustrate methods for providing explanations by harnessing argument-based templates. Toniolo \textit{et al.}~\cite{toniolo2020argumentation} introduce the Explain Argument Scheme, which models clinical information based on the reasons, types (of reasons) and levels (of abstraction) and shows a (pro or con) rationale for giving a particular drug to a patient. The novel Explanation-Question-Response, or EQR, argument scheme (first envisaged as a dialogue protocol sketched by McBurney, Parsons and Castagna~\cite{mcburney2021argument,castagna2022towards} and fully developed by Castagna \emph{et al.}~\cite{castagnaexplanation}) inspired the conversational agent devised by Castagna~\textit{et al.}~\cite{castagna2022providing,castagna6eqrbot} that delivers tailored justified recommendations within the healthcare domain, helping users self-manage their conditions.
These approaches leverage natural language snippets to convey user-friendly explanations. However, unlike our formalism, patterns of argumentative attacks are not taken into consideration. Recently, argumentation-based approaches have also been combined with LLMs to provide explainable and contestable claim verification \cite{freedman2025argumentative}.

% removed in eumas version
%In~\cite{Modgil:11}, Modgil and Bench-Capon explore the idea of attacking the attacks in AFs at the meta-level. Here, we focus on reasoning in the object-level. In both approaches, we can include arguments that represent human preferences and values to attack the attacks. We plan on exploring a comparison of different approaches in future work.

%\nk{placeholder for cyras work} ~\cite{cyras2018argumentation}.

\section{Conclusion}\label{sec:conc}
AI-enabled decision support systems~(DSSs) increasingly mediate high-stakes decisions, yet the rights to explanation and contestability enshrined in regulations such as the GDPR demand that their reasoning be made transparent to the people who rely on them. In this paper, we addressed this challenge by defining a novel formalism to represent argumentation frameworks~(AFs) using argument, attack, and explanation schemes. In our formalism, explanations can be expressed as explanation schemes during design time rather than reconstructed after the fact. We showed that richer explanations can be generated by extending the acceptable set of arguments with the acceptable attacks, enabling the explainability of both accepted and defeated arguments --- something existing argumentation-based approaches generally fail to provide~\cite{fan2015explanations,zeng2018context}. We introduced two algorithms, {\sug} and {\expaf}, to generate AFs for making decisions in DSSs, proved them sound and complete, and showed that the resulting explanations satisfy four established criteria. Together, these results show that explainability need not come at the cost of formal rigour: our approach retains the inferential guarantees of Dung-style argumentation while making the rationale behind every decision explicit and traceable. We demonstrated the approach on two real-world examples, from healthcare and security, released a prototype implementation, and formally related our approach to {\aspic}, showing it to be at least as expressive while additionally supporting explanation by design.

Several directions remain open for future work. First, regarding knowledge representation: in this work, arguments and attacks are instantiated from a static scheme knowledge base; an important next step is to explore how schemes and guideline rules could instead be learned automatically from data. Second, regarding the explanations themselves: our examples currently produce relatively simple textual explanations. We would like to investigate more sophisticated, personalised explanations --- for instance using machine learning techniques to adapt explanations to users' diverse backgrounds and needs --- and to study explanation delivery more systematically, building on the discussion in Section~\ref{sec:explanation}. We see our explanation templates, which translate the structured content of arguments and attacks into natural language, as a promising foundation for this richer personalisation, rather than an endpoint. Third, regarding evaluation: the explanations in this paper have not yet been validated with real users. Conducting user studies across domains such as healthcare and security will be essential to establish whether our framework's explanations are genuinely satisfying and actionable in practice. Finally, regarding delivery mechanisms: combining our argumentation-based formalism with LLM-based conversational agents is a promising avenue, potentially allowing the rigour of our formal explanations to be delivered through natural, interactive dialogue --- making DSSs both more transparent and more accessible to the people who depend on them.

\begin{acks}
The authors thank Dr Sanjay Modgil for his helpful review and feedback on an earlier version of this paper~\cite{eumas-20-explanation}.
\end{acks}

\section{Statements and declarations}

\subsection{Ethical considerations}
Not applicable.

\subsection{Consent to participate}
Not applicable.

\subsection{Consent for publication}
Not applicable.

\subsection{Declaration of conflicting interest}
The author(s) declared no potential conflicts of interest with respect to the research, authorship, and/or publication of this article.

\subsection{Funding statement}
This work was partially supported by the UK Engineering \& Physical Sciences Research Council~(EPSRC) under grant \#EP/P010105/1.

% if your bibliography is in bibtex format, use those commands:
%\bibliographystyle{ios1}
% Style BST file.
\bibliographystyle{SageV}
\bibliography{references}

\appendix

\section{Appendix: Relationships with \aspic}
\label{sec:mappings}

In the main body of the paper, we introduced our formal framework which is a high-level representation of argumentation frameworks specifically designed to provide a formal model of argument schemes that is underpinned by the standard Dungian argumentation semantics. This formalism stands on its own, but a natural question is how this relates to existing approaches to argumentation, and we answer this here. We do this by defining formal mappings between our approach and {\aspic}, as introduced in Section~\ref{sec:aspic}. There are two mappings, one which expresses \aspic\ in terms of our formalism, hence showing that our formalism encompasses \aspic; and one which demonstrates how to capture our formalism in \aspic. The latter is what we use in our implementation.

Note that we do not provide a mapping for all aspects of our model --- our model includes explainability features by design (Section~\ref{sec:explanation}), which cannot be easily represented in \aspic. Instead, we give one mapping that captures all the elements of an \aspic\ theory in a scheme knowledge base, and a second that captures all  the elements of a scheme knowledge base, aside from the explainability features, in an \aspic\ theory. We then identify the conditions under which the original and the mapped representation generate the same set of acceptable arguments.

\subsection{Representing {\aspic} in our formalism}
\label{sec:at:skb}

We first show formally how to represent elements of the \aspic\ system in our approach. As above, we start with showing that we can capture the elements of an \aspic\ argumentation theory $AT$ (Definition~\ref{def:aspic:at}) in a scheme knowledge base $SKB$~(Definition~\ref{def:kb}).

\begin{myprop}\label{prop:at-skb}
An {\aspic}\ argumentation theory $AT$ can be represented as a scheme knowledge base $SKB_{AT} = \langle \mathcal{L}_{AS}, AS, ATS, ES, ASCQ, ex\rangle$.
\end{myprop}

\begin{proof}
From Definition~\ref{def:aspic:at}, we know that $AT$ is a pair $\langle \mathcal{S}, \mc{K}\rangle$, where $\mathcal{S}$ is an Argumentation System with a language $\mathcal{L}$, along with contraries and contradictories, strict and defeasible rules $\Rules_s$ and $\Rules_d$, and a naming convention $n$ for defeasible rules, while from Definition~\ref{def:aspic:kb}, $\mc{K}$ is a set of premises and axioms (themselves elements from~$\mathcal{L}$). Element by element we show how these can be represented in an $SKB$.
\begin{enumerate}
    \item The language of $SKB_{AT}$, $\mathcal{L}_{AS}$, is exactly $\mathcal{L}$, complete with contraries and contradictories. 
    \item Each element of $\Rules_s$ and $\Rules_d$ maps to an argument scheme $\texttt{as}$ in $AS$, where $\texttt{as}.P$ are the antecedents $\phi_i$ of the rule, and $\texttt{as}.c$ is the consequent $\phi$. 
    \item Each scheme has a unique name (as in Table~\ref{tab:attacks}), and each scheme representing a defeasible rule takes the name generated by the naming function $n$. We can do this through a naming function $n_{AS}$ for the $AS$ in $SKB_{AT}$ such that $n_{AS}(as)$ generates the same name as $n$ provides for the corresponding defeasible rule. ($n_{AS}$ generates names for schemes representing strict rules also, but these have no corresponding element in \aspic.)
    \item $SKB_{AT}$ collects the premises and axioms from $\mc{K}$.
    \item $ES = \emptyset$.
\end{enumerate}
These elements are sufficient to allow the elements of $AT$ to be represented. To ensure that the same set of arguments can be built from $SKB_{AT}$ and $AT$ we need to add some additional schemes to $AS$. A key difference between the notion of argument in the two systems is that in \aspic, every premise or axiom becomes an argument, whereas in our approach arguments are only created from schemes. Thus, with the mapping as defined so far, none of the premise/axiom arguments will be created. To ensure that they are, $AS$ needs an additional scheme $\texttt{as}_i$ for each premise and axiom of the form $\texttt{as}_i=\langle\{p_i\}, p_i, \{\}\rangle$. In the presence of the premise/axiom $p_i$, this will then create an \aspic\ argument $\langle \{p_i\}, p_i\rangle$ with $p_i$ as both antecedent and consequent.

\textbf{Attack Mapping.} Finally, to capture the same attacks as $AT$, we need to explicitly add attack schemes to $ATS$ to represent those attacks. We can do this as follows. Note that we make no claim  that this is the most efficient way to include the attacks --- there may be ways to create generic schemes that have the same effect --- just that this approach ensures that the attacks can be generated.
\begin{itemize} 
\item[-] \textit{Undermining} attacks are captured by adding a critical question to $ASCQ$ for every ordinary premise of every scheme in $AS$. Each of these critical questions generates an attack on any argument generated by the scheme if there is an(other) argument for the contrary or contradictory to the premise of the scheme.
\item[-] \textit{Rebutting} attacks are captured by adding a critical question to $ASCQ$ for every scheme representing a defeasible rule from $AT$. Each of these critical questions generates an attack on any argument generated by the scheme if there is an(other) argument with a conclusion that is a contrary/contradictory to the conclusion of the scheme.
\item[-] \textit{Undercutting} attacks are captured by adding a critical question to $ASCQ$ for every scheme representing a defeasible rule from $AT$. Each of these critical questions generates an attack on any argument generated by the scheme if there is an(other) argument with a conclusion that is a contrary/contradictory to the name of the scheme.
\end{itemize}
Note that $SKB_{AT}$ does not contain any explanation schemes. These are not required to capture $AT$.
\end{proof}
Broadly speaking, the mapping copies every premise and axiom and turns every \aspic\ rule $r$ into an argument scheme $\texttt{as}=\langle\{p_1,...,p_n\}, c, \{\}\rangle$ which will have a scheme instantiation $\texttt{as}_1=\langle Prem(as), Conc(as) \rangle$, assuming that the knowledge base $KB$ includes all the predicates $p_i$.  Whereas attacks do not have to be represented in $AT$, they are captured in $SKB_{AT}$ by ensuring that elements are added to the set of critical questions for each scheme that captures a rule.

The next aspect to consider is what arguments can be constructed from both $AT$ and $SKB_{AT}$. To do that, we need to have a notion of when an \aspic\ argument and an argument in our formalism represent the same line of reasoning:
\begin{definition}
Given an \aspic\ argumentation theory $AT$ and a scheme knowledge base $SKB$, that represents it, as described in Proposition~\ref{prop:at-skb}, where $AT$ and $SKB$, respectively, have sets of arguments $\mathcal{A}_{AT}$ and $\mathcal{A}_{SKB}$ derived from them:
\begin{itemize}
    \item An argument $A_{AT}\in \mathcal{A}_{AT}$ is \emph{equivalent} to an argument $A_{SKB}\in \mathcal{A}_{SKB}$ iff either 1) there is a strict rule $r = \phi_1,...,\phi_n \to \phi$ in $AT$ and an $\texttt{as}=\langle\{ \phi_1,...,\phi_n\}, \phi, \{\}\rangle$ with no critical questions, or 2) there is a defeasible rule $r = \phi_1,...,\phi_n \To \phi$ in $AT$ and an $\texttt{as}=\langle\{\phi_1,...,\phi_n\}, \phi, \{\}\rangle$ with critical questions; $A_{AT}$ contains sub-arguments with conclusions $\phi_1,...,\phi_n$; and $\phi_1,...,\phi_n$ are either the conclusions of arguments in $\mathcal{A}_{SKB}$ or are premises or axioms in $SKB$.
    \item Sets of arguments $\mathcal{A}'_{AT}\subseteq \mathcal{A}_{AT}$ and $\mathcal{A}'_{SKB}\subseteq \mathcal{A}_{SKB}$ are \emph{equivalent}, iff for every argument $A_i$, in $\mathcal{A}'_{AT}$ there is exactly one argument $A^{SKB}_i$ in $\mathcal{A}'_{SKB}$ that is equivalent to it, and $\mathcal{A}'_{SKB} = \bigcup_i\{A^{SKB}_i\}$.
\end{itemize}
\label{def:arg:equiv}
\end{definition}

In other words, an \aspic\ argument is equivalent to an argument in our formalism that is built from schemes that are translations, as defined in Proposition~\ref{prop:at-skb}, of the rules in that \aspic argument, applied in the same way. The translation requires that the language $\mathcal{L}_{AS}$ used by the SKB is exactly the language $\mathcal{L}$ used by $AT$, so the difference between the two kinds of arguments is just the syntax that captures the structure of the arguments. Equally, a set of \aspic\ arguments is equivalent to a set of arguments in our formalism if every \aspic argument has an equivalent in the other set, and that other set only contains arguments that have an \aspic\ equivalent. Given Definition~\ref{def:arg:equiv}, we can show:

\begin{myprop}\label{prop:lemma-arg}
Given an \aspic\ argumentation theory $AT$ and a scheme knowledge base $SKB_{AT}$ that represents it, as described in Proposition~\ref{prop:at-skb}, the sets of arguments derived from them, $\mathcal{A}_{AT}$ and $\mathcal{A}_{{SKB}_{AT}}$, are equivalent.
\end{myprop}

\begin{proof}
Assume that $AT$ includes the defeasible rule $r$, where the conjunction of premises/axioms $p_i$ implies the conclusion ($p_1,...,p_n \Rightarrow c$) and $r \in \mathcal{R}_d$, where $\mathcal{R}_d$ is the set of defeasible rules in $AT$. Assume further that the knowledge base $\mc{K}$~(Definition~\ref{def:aspic:kb}) includes all the premises/axioms $p_i$, where $i$=$1,..,n$. We can then generate $n+1$ arguments from $AT$. Each premise $p_i$ will be translated into an argument $A_i$ in the form $\langle \{p_i\},p_i \rangle$ (hence $n$ arguments), then the use of defeasible rule $r$ will result in the generation of one additional argument $A_{n+1}$, which can be represented as `$A_{n+1}: A_1,...,A_n \Rightarrow c$'.

Proposition~\ref{prop:at-skb} tells us that $SKB_{AT}$ includes the argument scheme $\texttt{as}_{n+1}=\langle\{p_1,...,p_n\}, c, \{\}\rangle$, along with the predicates $p_i$. An $AS$ argument $A_{AS}$ that is equivalent to  $A_{n+1}$ is then generated from this scheme: $Prem(A_{n+1})=\mathsf{Prem}({as}_{n+1})$, $Conc(A_{n+1})=\mathsf{Conc}({as}_{n+1})$. Similarly, the schemes $\texttt{as}_i$ will give rise to a set of arguments equivalent to the $A_i, 1\leq i \leq n$. These are: $Prem(A_{i})=\mathsf{Prem}({as}_i)$, $Conc(A_i)=\mathsf{Conc}({as}_i)$.

In more complex cases, \aspic\ arguments can contain sub-arguments $A_i, 1\leq i \leq n$ in $A_{n+1}: A_1,...,A_n \Rightarrow c$ that are not simple premise arguments of the form $\langle \{p_i\},p_i \rangle$, but are themselves arguments like $A_{n+1}$ that are made up of a rule and either the premises of the rule, or arguments with conclusions that are the premises of the rule. Given what we have shown already, the rule will be represented as an argument scheme in $SKB_{AT}$. That is any premises will be represented as argument schemes of the form $\langle\{p_i\}, p_i, \{\}\rangle$, and any sub-arguments can be recursively represented in a similar way.

Overall, for every argument in $A_{AT}$, there will be an equivalent argument in $SKB_{AT}$, and hence the sets of arguments themselves will be equivalent.
\end{proof}

Next we want to look at the attacks generated by the two representations. To do that, we need to specify when the sets of attacks that originate from \aspic\ theories and scheme knowledge bases are equivalent. We have:

\begin{definition}
Given an \aspic\ argumentation theory $AT$ and a scheme knowledge base $SKB$ which have sets of arguments $\mathcal{A}_{AT}$ and $\mathcal{A}_{SKB}$, and sets of attacks $\mathcal{C}_{AT}$ and $\mathcal{C}_{SKB}$ derived from them:
\begin{itemize}
    \item An attack $C_{AT}\in \mathcal{C}_{AT}$ is \emph{equivalent} to an attack $C_{SKB}\in \mathcal{C}_{SKB}$ iff $\mathcal{C}_{AT} = (a, b)$ and $\mathcal{C}_{SKB} = (a', b')$, and arguments $a$ and $a'$ are equivalent and arguments $b$ and $b'$ are equivalent.
    \item Sets of attacks $\mathcal{C}'_{AT}\subseteq \mathcal{C}_{AT}$ and $\mathcal{C}'_{SKB}\subseteq \mathcal{C}_{SKB}$ are \emph{equivalent}, iff for every attack $C_i$, in $\mathcal{C}'_{AT}$ there is exactly one attack $C^{SKB}_i$ in $\mathcal{C}'_{SKB}$ that is equivalent to it, and $\mathcal{C}'_{SKB} = \bigcup_i\{C^{SKB}_i\}$.
\end{itemize}
\label{def:att:equiv}
\end{definition}

Armed with this definition, we can then show:
\begin{myprop}\label{prop:attacks}
Given an \aspic\ argumentation theory $AT$ and a scheme knowledge base $SKB_{AT}$ that represents it, as described in Proposition~\ref{prop:at-skb}, the set of attacks between the arguments, $\mathcal{A}_{AT}$ and $\mathcal{A}_{{SKB}_{AT}}$, derived from  $AT$ and $SKB_{AT}$ respectively are equivalent.
\end{myprop}

\begin{proof}
$\mathcal{A}_{AT}$ will have some set of attacks $\mathcal{C}_{AT}$, and these will be a combination of undermining, rebutting and undercutting attacks. Consider two arguments $A$ and $B$ where $A$ undermines $B$. This means that $B$ has some (ordinary) premise $\phi$ such that $A$ has the conclusion $\overline{\phi}$. By Proposition~\ref{prop:lemma-arg}, $SKB_{AT}$ will have arguments $A'$ and $B'$ that are equivalent to $A$ and $B$, so $A'$ will have the conclusion $\overline{\phi}$ and $B'$ will have $\phi$ as a premise. By Proposition~\ref{prop:at-skb}, $SKB_{AT}$ will also include an argument/attack scheme representing a critical question that challenges the premise $\phi$. In the presence of $A$, and its conclusion $\overline{\phi}$, this scheme will generate an attack on $B$.

The same process will occur for every other undermining attack in $\mathcal{C}_{AT}$, and the schemes for rebutting and undercutting attack from Proposition~\ref{prop:lemma-arg} will ensure that for every such attack in $\mathcal{C}_{AT}$, the relevant attack between arguments in $\mathcal{A}_{{SKB}_{AT}}$ exists.

Thus the sets of attacks between the arguments, $\mathcal{A}_{AT}$ and $\mathcal{A}_{{SKB}_{AT}}$ are equivalent.
\end{proof}
Then we have:
\begin{mycorollary}\label{prop:acceptable}
Given an \aspic\ argumentation theory $AT$ and a scheme knowledge base $SKB_{AT}$ that represents it, as described in Proposition~\ref{prop:at-skb}, the set of accepted arguments under any semantics will be equivalent.
\end{mycorollary}
\begin{proof}
    From Proposition~\ref{prop:lemma-arg}, $AT$ and $SKB_{AT}$ generate equivalent sets of arguments, and from Proposition~\ref{prop:attacks}, these sets of arguments have equivalent attacks. Translating each pair of arguments and attacks into a Dung framework will generate the same $AF$, and hence they will have the same acceptable arguments under any semantics.
\end{proof}

This shows that everything that can be captured in \aspic\ can also be captured in our approach --- from a representational point of view, there is nothing one has to give up by using our approach rather than \aspic, while also gaining the ability to explicitly include explanations. (As the next section will formally show, our approach is also more general than \aspic\ in terms of the kinds of argument and attack that it can express, so can represent things that \aspic\ cannot.)

%\subsection{An Algorithm to Represent ASPIC$^+$ Arguments}
%\nk{updated}
To conclude this section, we introduce the {\argaspic} algorithm that defines a translation from {\aspic} arguments into arguments in our formal model~(Definition~\ref{def:arg}). This complements the translation in Proposition~\ref{prop:at-skb}, which shows how to translate elements of an \aspic\ $AT$ into an $SKB$. The algorithm takes a set of {\aspic} arguments as an input, and it returns a set of arguments $Args$ (formalized according to Definition~\ref{def:arg}) and a set of $\mathit{SubArgs}$ (formalized according to Definition~\ref{def:subarg}). The set of arguments $Args$ is initialized to empty set (line 1). For each {\aspic} argument ($a$) that does not consist of a premise alone (i.e. $Prem(a)$ is different than $Conc(a)$), $Sub$ function is used to get the subarguments of $a$; then the argument itself is removed from this set, which is then assigned to $subargs$ (line 6). $ConcSet$ is a function that returns the set of conclusion predicates resulting from each subargument. If there are $N$ subarguments, each subargument will have one conclusion predicate; hence, $ConcSet$ will return a set of $N$ predicates. $Conc$ function will return the conclusion predicate for the argument $a$. $\mathsf{arg}$ will then be used to construct an argument in our formal model (line 7). Note that a standard scheme name, `aspic', is used for the initialization of the arguments. If the resulting argument is not part of $Args$ already, it will be added to the current set of $Args$. At this point, the algorithm successfully translates all the {\aspic} arguments into our formal model. The next step is defining the subsumption relations between the arguments (lines 10-14). $\mathit{SubArgs}$ is a dictionary (i.e. a set of key-value pairs) that will keep an argument as a key, and the set of its subarguments as a value; $\mathit{SubArgs}$ is initialized as an empty set (line 10). Each argument $arg$ is compared against each argument $supArg$---which is the parent argument of the subargument, if the conclusion of $arg$ is one of the premises in $supArg$, then $arg$ becomes a subargument of $supArg$~(line 14). The algorithm returns the set of $Args$ and $\mathit{SubArgs}$~(line 15).

\begin{algorithm}[htb]
\caption{\argaspic($\mathcal{A}$)} \label{alg:aspic-arg}
\textbf{Input:} {$\mathcal{A}$, the set of ASPIC+ arguments} \\
\textbf{Output:}  {$Args$, the set of arguments in our model}\\
\textbf{Output:}  {$SubArgs$, the set of arguments together with their subsumption relations}
\begin{algorithmic}[1]
%\Require {$KB$, the knowledge base}

\State $Args \gets \{\}$

\ForAll {$a$ in $\mathcal{A}$}
\If{$Prem(a) == Conc(a)$} 
        \State continue 
    \Else \Comment{$a$ includes a strict or defeasible rule}
        \State $subargs \gets Sub(a).remove(a)$ 
        \State $arg \gets \mathsf{arg}('aspic', ConcSet(subargs), Conc(a))$
        \If{$arg \notin Args$} 
            \State $Args \gets Args \cup \{arg\}$
        \EndIf
\EndIf
\EndFor

\State $SubArgs \gets \{\}$

\ForAll {$arg$ in $Args$}
    \ForAll {$supArg$ in $Args$}
        \If{$arg.conc \in supArg.prem$} 
            \State $SubArgs[supArg] \gets SubArgs[supArg] \cup \{arg\}$
        \EndIf
    \EndFor    
\EndFor

\State \Return $Args, SubArgs$

\end{algorithmic}
\end{algorithm}

\subsection{Representing our formalism in {\aspic}}

Above we showed how our approach can be used to capture an \aspic\ $AT$ in an $SKB$ and showed that we can build an $SKB$ such that it has the same (in the sense of Definition~\ref{def:arg:equiv}) set of acceptable arguments. In this section, we look at the converse --- how our formalism can be captured in \aspic, and again look at what arguments can be inferred from both representations. We start with:

\begin{myprop}\label{prop:skb-at}
A scheme knowledge base, $SKB$, can be represented as an {\aspic}\ argumentation theory, $AT_{SKB}$.
\end{myprop}

\begin{proof}
From Definition~\ref{def:kb}, we know that $SKB$ is made up of a language $\mathcal{L}_{AS}$, a set of schemes $AS$, a set of attack schemes $ATS$, a set of explanation schemes $ES$, a set of critical questions $ASCQ$, and a function $ex$ that maps argument schemes in $AS$ to explanation schemes $ES$, $ATS$ and $ASCQ$. We also know, from Definition~\ref{def:aspic:at}, that $AT_{SKB}$ is a pair $\langle \mathcal{S}, \mc{K}\rangle$, where $\mathcal{S}$ is an Argumentation System with a language $\mathcal{L}$, along with contraries and contradictories, strict and defeasible rules $\Rules_s$ and $\Rules_d$, and a naming convention $n$ for defeasible rules, while from Definition~\ref{def:aspic:kb}, $\mc{K}$ is a set of premises and axioms (themselves elements from $\mathcal{L}$). Item by item we can show that for the elements of $SKB$: 
\begin{enumerate}
    \item The language $\mathcal{L}$ of $AT_{SKB}$ is just $\mathcal{L}_{AS}$, with the function $\overline{\cdot}$ capturing any contraries and contradictories in $\mathcal{L}_{AS}$ (these are not characterised by a function in $SKB$). 
    \item Each argument scheme $\texttt{as}$ in $AS$ and $ASCQ$ maps to an element of $\Rules_s$ and $\Rules_d$ where $\texttt{as}.P$ are the antecedents $\phi_i$ of the rule, and $\texttt{as}.c$ is the consequent $\phi$. Where there are no critical questions relating to $\texttt{as}$, the rule is in $\Rules_s$, otherwise it is in $\Rules_d$.
    \item Every attack scheme $\texttt{ats}$ in $ATS$ becomes one or more defeasible rules. $\texttt{ats}$ identifies two arguments, and any additional premises become premises of the rule. Each argument is identified by the name of the scheme that generates it, allowing an asymmetric attack to be modelled by an undercutting attack (on the contrary/contradictory of the rule that models the relevant scheme). If the attack scheme is symmetric, two undercutting rules are required to model it.
    \item Each scheme $\texttt{as}$ has a unique name (as in Table~\ref{tab:attacks}), and the naming function $n$ gives this name to a defeasible rule that the scheme maps to. If the scheme maps to a strict rule, the unique name is lost. Since the name is only used by a critical question, and there are no critical questions for strict rules, no information is lost. 
    \item The premises and axioms in $\mc{K}$ are the premises and axioms and premises of $SKB_{AT}$.
    \item $ES$ and $ex$ are not captured.
\end{enumerate}
\end{proof}

The mapping here represents every argument scheme as a defeasible rule, every critical question as a defeasible rule with a conclusion that attacks the rule representing the original scheme, and every attack scheme as a defeasible rule that creates an attack between the two relevant arguments.

This mapping, as we will see below, captures all the elements of the $SKB$~(except $ES$ and $ex$). However, to ensure, as above, that the translation from one formalism to the other gives us the same results, we need to constrain $SKB$. The issue is that, depending on the attack schemes, an $SKB$ may not recognize ``obvious'' attacks such as that between arguments with conclusions $\phi$ and $\overline{\phi}$. Any $SKB$ which does not recognize the attacks in \aspic\ will not generate the same conclusions as its \aspic\ equivalent. So we define:
\begin{definition}
A \emph{proper} scheme knowledge base is one which includes attack schemes that capture \aspic\ rebutting, undermining and undercutting attacks.    
\end{definition}
For a discussion of what these schemes look like, see the proof of Proposition~\ref{prop:at-skb}.

Unlike the case in Proposition~\ref{prop:lemma-arg}, in general we do not get exactly the same arguments from an $SKB$, even a proper one, and its translation into \aspic. If neither $SKB$ or its translation generate any arguments, then we, vacuously, have the same arguments from both, but as soon as we can build any arguments from them, we get more arguments from the translation than from $SKB$:

\begin{myprop}\label{prop:lemma-arg2}
Given a proper scheme knowledge base $SKB$ and an \aspic\ argumentation theory $AT_{SKB}$ that represents it, as described in Proposition~\ref{prop:skb-at}, if the set of arguments derived from $SKB$, $\mathcal{A}_{SKB}$, is non-empty, then it is equivalent to a strict subset of the set of arguments, $\mathcal{A}_{{AT}_{SKB}}$, derived from $AT_{SKB}$.
%\todo{Question from Betsy about empty sets of arguments.}
\end{myprop}
\begin{proof}

Assume that $SKB$ includes the argument scheme $\texttt{as}_{n+1} =\langle\{p_1,...,p_n\}, c, \{\}\rangle$, along with the predicates $p_i$. Proposition~\ref{prop:skb-at} tells us that $AT_{SKB}$ will then include the rule $r$, where the conjunction of premises/axioms $p_i$ implies the conclusion (either $p_1,...,p_n \to c$ or $p_1,...,p_n \To c$) and $r \in \mathcal{R}_d$ or $r \in \mathcal{R}_s$, where $\mathcal{R}_d$ and $\mathcal{R}_s$ are the sets of defeasible and strict rules, respectively, in $AT$. Similarly the knowledge base $\mc{K}$ (Definition~\ref{def:aspic:kb}) will include all the premises/axioms $p_i$, where $i$=$1,..,n$.

The scheme $\texttt{as}_{n+1}$ will give rise to a single $AS$ argument $A_{AS}$ such that $Prem(A_{n+1})=\mathsf{Prem}({as}_{n+1})$, $Conc(A_{n+1})=\mathsf{Conc}({as}_{n+1})$. At the same time, $AT_{SKB}$ can generate $n+1$ arguments. This is because each premise $p_i$ will generate an argument $A_i$ in the form $\langle \{p_i\},p_i \rangle$ (hence $n$ arguments), then the use of the rule $r$ will result in the generation of one additional argument $A_{n+1}$, which can be represented as either `$A_{n+1}: A_1,...,A_n \to c$' or `$A_{n+1}: A_1,...,A_n \To c$' depending on whether the rule is strict or defeasible.

In more complex cases, arguments from $SKB$ can contain arguments in the sense that some or all of the premises of a scheme are the conclusions of arguments $A_i$ rather than simple premises $p_i$. Each such argument will be constructed exactly as above in a potentially recursive process depending on whether the antecedents of the relevant scheme are simple premises/axioms or the conclusions of other schemes. The $AS$ argument will eventually bottom out in a premise/axiom in $SKB$. An analogous process will give rise to an equivalent argument in $AT_{SKB}$ which bottoms out in arguments of the form $\langle\{p_i\},p_i \rangle$.

Consider the resulting set of arguments $\mathcal{A}_{{AT}_{SKB}}$ being partitioned into three sets. The first set $\mathcal{A}^s_{{AT}_{SKB}}$ are all the arguments built directly from premises and axioms, all of the form $\langle\{\phi_i\},\phi_i \rangle$. The remaining arguments all involve at least one rule $r$. The second partition of $\mathcal{A}_{{AT}_{SKB}}$ are all the arguments $A\in\mathcal{A}_{{AT}_{SKB}}$ such that $TopRule(A)$ represents an attack scheme. We will call this set $\mathcal{A}^a_{{AT}_{SKB}}$. The final partition $\mathcal{A}^r_{{AT}_{SKB}}$ are all the arguments that only involve rules that do not represent an attack scheme. Every argument in  $\mathcal{A}^r_{{AT}_{SKB}}$ will have an equivalent in $\mathcal{A}_{SKB}$, but $\mathcal{A}_{SKB}$ will not contain the equivalent of any argument in $\mathcal{A}^s_{{AT}_{SKB}}$ or $\mathcal{A}^a_{{AT}_{SKB}}$, and there will always be at least one such argument in $\mathcal{A}^s_{{AT}_{SKB}}$ if $\mathcal{A}_{SKB}$ (and hence $\mathcal{A}^s_{{AT}_{SKB}}$) is not null. Hence $\mathcal{A}^r_{{AT}_{SKB}}$ is a strict subset of $\mathcal{A}_{{AT}_{SKB}}$, and the result holds.
\end{proof}
This result is a reflection of two differences between our formalism and \aspic. First, in our formal model, axioms/ordinary premises are only used in the generation of arguments; they are not arguments themselves. However, in \aspic\ single axioms/ordinary premises are themselves arguments. We define the notion of singleton arguments to allow us to distinguish these:
\begin{definition}
    Given an argumentation theory $AT$, a \emph{singleton argument} is an argument of the form $\langle\{\phi_i\},\phi_i \rangle$, where $\phi_i \in\mc{K}$.
\end{definition}

Second, the creation of an attack in our model requires the instantiation of an attack scheme, and so it is explicitly represented in $SKB$. In contrast, in \aspic\ the attacks are implicit. As a result when we represent an $SKB$ in \aspic, the attack schemes become rules that generate arguments which capture the attacks. However those arguments have no counterpart in our approach. To distinguish these arguments we define:
\begin{definition}
    Consider a proper scheme knowledge base $SKB$, with a set of attack schemes $ATS$, and an \aspic\ argumentation theory $AT_{SKB}$ that represents it, as described in Proposition~\ref{prop:skb-at}. Every argument $A$ in the set of arguments $\mathcal{A}_{{AT}_{SKB}}$ derived from $AT_{SKB}$ such that $TopRule(A)$ represents an attack scheme $\texttt{ats}\in ATS$ is an \emph{attack argument}.
\end{definition}

It is the \emph{singleton arguments} and the \emph{attack arguments} that are the difference between $\mathcal{A}_{SKB}$ and $\mathcal{A}_{{AT}_{SKB}}$:

\begin{mycorollary}
\label{cor:skb:at:equiv}
Given a scheme knowledge base $SKB$ and an \aspic\ argumentation theory $AT_{SKB}$ that represents it, as described in Proposition~\ref{prop:skb-at}, the set of arguments derived from $SKB$ is equivalent to the set of arguments, 
${\mathcal{A}^{r}}_{{AT}_{SKB}}$, derived from $AT_{SKB}$ that are neither singleton arguments nor attack arguments.
\end{mycorollary}

\begin{proof}
    Immediate from the proof of Proposition~\ref{prop:lemma-arg2}
\end{proof}

Although the sets of arguments from $SKB$ and $AT_{SKB}$ are different, it turns out that if we just consider the subset of arguments from $AT_{SKB}$ that are equivalent to those from $SKB$ --- that is the arguments that are neither attack arguments nor singleton arguments --- we can show that the subset that is accepted is equivalent to the subset of the arguments derived from $SKB$ that are accepted as follows:

\begin{myprop}\label{prop:acc:skb-at}
Consider a proper scheme knowledge base $SKB$ and an \aspic\ argumentation theory $AT_{SKB}$ that represents it, as described in Proposition~\ref{prop:skb-at}, and the sets of arguments $\mathcal{A}_{SKB}$ and $\mathcal{A}_{{AT}_{SKB}}$ derived from them. Consider further the subset $\mathcal{A}^r_{{AT}_{SKB}}$ of the non-singleton and non-attack elements of $\mathcal{A}_{{AT}_{SKB}}$. The set of accepted arguments of $\mathcal{A}_{SKB}$ and $\mathcal{A}^r_{{AT}_{SKB}}$ will be equivalent under any semantics.
\end{myprop}

\begin{proof}
    Corollary~\ref{prop:acceptable}, which provides a similar result for the representation of an \aspic\ theory in an SKB, hinges on the sets of arguments and attacks derived from the two representations being equivalent. Here we already know (from Corollary~\ref{cor:skb:at:equiv}) that the two sets of arguments are equivalent, so we focus on the attacks and their effect (or not) on the acceptability of the two sets of arguments.

   As described in the proof of Proposition~\ref{prop:skb-at}, every attack scheme in $SKB$ is captured as a rule in $AT_{SKB}$. This translation is such that whenever the conditions exist for the attack scheme $\texttt{ats}$ to generate an attack from argument $A$ on argument $B$, where $A, B\in \mathcal{A}_{SKB}$, there are arguments with conclusions that instantiate the scheme to create an attack from $A$ on $B$. The rule in $AT_{SKB}$ that captures $\texttt{ats}$ generates an argument $C$ that attacks $B$. $C$ has  sub-argument $A_{AT}$, where $A_{AT}$ is the equivalent of $A$ that is generated by $AT_{SKB}$.
   
   So, the above, along with Proposition~\ref{prop:lemma-arg2} and Corollary~\ref{cor:skb:at:equiv} and their proofs, tells us that for every pair of arguments $A'$ and $B'$ in $\mathcal{A}_{SKB}$ such that $A'$ attacks $B'$, there will be arguments $C$ and $B$ in $\mathcal{A}_{AT_{SKB}}$ with $C$ having a sub-argument $A$ and $A$ and $B$ being equivalent to $A'$ and $B'$ respectively. In addition to $A$, $B$ and $C$, $\mathcal{A}_{AT_{SKB}}$ will also include singleton arguments $A_i$ and $B_i$ for each antecedent of $A$ and $B$, respectively, that are premises or axioms. $C$ is an attack argument.

   Considering just this minimal set of arguments, we can see that if $A$ and $A'$ have the same acceptability status (that is whether they are acceptable or are not acceptable), $B$ will have the same acceptability status as $B'$ --- there is a single attack on $B$/$B'$ and while the acceptability of $B$/$B'$ will depend on the semantics and whether $A$ (and hence $C$) and $A'$ are acceptable, their acceptability statuses will be the same.

   Now consider other arguments, call these arguments collectively $\mathcal{A}^a_{SKB}$, in $\mathcal{A}_{SKB}$ that attack $A'$ or $B'$. These will be modelled in $AT_{SKB}$ in exactly the same way as the attack of $A'$ on $B'$ is modelled, and so, exactly as we have argued so far, will not cause $A$ and $A'$, or $B$ and $B'$ to differ in acceptability status.

   Next, we have to consider attacks related to the singleton and attack arguments in $\mathcal{A}_{AT_{SKB}}$ since these might potentially affect the acceptability of arguments in $\mathcal{A}^r_{AT_{SKB}}$. Attacks on singleton arguments like the $A_i$ and $B_i$, for example, would lead to attacks on $A$ and $B$. There are two ways such attacks might occur. One is from the arguments in $\mathcal{A}^a$, which, as argued above, won't change the acceptability status of $A$ or $B$. The other is because one of the singleton arguments conflicts with something in $AT$ that leads to an attack that is not captured in $SKB$. However, since $SKB$ is proper, such an attack will be explicitly represented in $SKB$ and so this will also be due to an argument in $\mathcal{A}^a$ that is already considered.

   Finally, we consider attacks on attack arguments like $C$. Again there are two ways this might arise. First, it may arise from an argument scheme that is explicitly in $SKB$. In that case it will be due to an argument in $\mathcal{A}^a$ and already taken care of. Second, it might be an additional \aspic\ attack on one of the elements of $C$ (for example an underminer of the rule that implements $C$). In this case, the fact that $SKB$ is proper, again means that the argument in question would already be represented in $SKB$ and thus be another of the arguments in $\mathcal{A}^a$.
   
   With that, we have considered all possible attacks on all the arguments in $\mathcal{A}_{AT_{SKB}}$, and found that for the arguments in $\mathcal{A}^r_{AT_{SKB}}$, the only attacks that bear on their acceptability are those that have equivalents in $\mathcal{A}_{SKB}$. Thus $\mathcal{A}_{SKB}$ and $\mathcal{A}_{{AT}_{SKB}}$ are both equivalent (by Corollary~\ref{cor:skb:at:equiv}) and have equivalent attacks. Thus the set of accepted arguments of $\mathcal{A}_{SKB}$ and $\mathcal{A}^r_{{AT}_{SKB}}$ will be equivalent under any semantics.
\end{proof}

Note that this result depends on $SKB$ being proper. If it were not, we could show that no such relation holds. Again this speaks to the greater generality of our approach. Not only can it capture \aspic\ in the sense demonstrated in ~\ref{sec:at:skb}, that any \aspic\ theory can be captured in our approach such that the conclusions derived for it are the same, but also that it can capture representations that evade \aspic (those non-proper SKBs that will have different derived conclusions from the \aspic\ theory they map into).

\subsection{Discussion}

This appendix set out to establish part of the relationship between our approach to argumentation and \aspic. It has done that by showing one way in which an \aspic\ theory can be mapped into an SKB, and  one way in which an SKB can be mapped into an \aspic\ theory. That in turn allowed us to examine the conclusions of the SKB and \aspic\ representations of the same knowledge finding that our mapping from \aspic\ yields an SKB representation with equivalent acceptable arguments, while our mapping from SKB into \aspic\ only has the same property once we have explicitly captured all the attacks that \aspic\ infers implicitly (that is what restricting an SKB to be proper does). Both of these results suggest that our approach is more general than \aspic\ in some sense, though one might also question the wisdom of creating an SKB representation that did not derive attacks from the kinds of conflict that drive rebutting, undermining and undercutting attacks. We also note that since our mapping from SKB into \aspic\ generates more arguments than SKB does directly, there is a different sense in which \aspic\ is more general also.

The final point to make is that this appendix has only explored the mapping between part of an SKB and \aspic. Another key aspect of our approach is the ability to specify explanation schemes, which can be used to create explanations for the reasoning. Hence, our approach provides more transparency for acceptable argument and attacks. 

\end{document}